\documentclass[12pt]{article}
\usepackage{graphicx,amsmath,mathtools,amssymb,amsthm,booktabs,enumitem,xcolor,hyperref,url,natbib,subcaption}
\usepackage[most]{tcolorbox}
\usepackage{listings}
\newcounter{algblock}
\lstdefinestyle{algpy}{
  language=Python,
  basicstyle=\ttfamily\scriptsize,
  keywordstyle=\color{blue!65!black}\bfseries,
  commentstyle=\color{green!45!black}\itshape,
  stringstyle=\color{red!55!black},
  numbers=left, numberstyle=\tiny\color{gray}, numbersep=8pt,
  showstringspaces=false, columns=fixed, keepspaces=true,
  frame=none, aboveskip=0pt, belowskip=0pt, xleftmargin=14pt,
}
\usepackage{float}

\newcommand{\Real}{\mathbb{R}}
\newcommand{\Exp}{\mathbb{E}}
\newcommand{\norm}[1]{\left\lVert #1 \right\rVert}
\newcommand{\ip}[1]{\langle #1 \rangle}
\newcommand{\Rhat}{\hat{R}}
\newcommand{\rhat}{\hat{r}}
\newcommand{\argmaxop}{\operatorname*{arg\,max}}
\newcommand{\argminop}{\operatorname*{arg\,min}}

\providecommand{\keywords}[1]{\noindent\textbf{Keywords:} #1}

\title{Depth as a Unified Knob: \\
Hidden-State Rotation Co-Governs Reasoning and Safety in Loop LMs}
\author{Wang Rui\textsuperscript{*} \\
Department of Chemical Engineering, Tsinghua University \\
\textsuperscript{*}Corresponding author: r-wang18@tsinghua.org.cn \\
ORCID: 0000-0002-2362-3214}
\date{\today}

\begin{document}
\maketitle

\begin{abstract}
Loop-structured language models (LoopLMs) expose an inference-time depth knob
that selects how many internal recurrent loops are read out prior to token
generation.  While per-token compute is fixed in current implementations, both
reasoning accuracy and safety refusal rate covary strongly with the selected
depth --- yet the unifying mechanism behind this co-movement remains poorly
understood.

We present \textbf{reasoning-cascading commitment}, a generative mechanism that
unifies both phenomena under a single architectural root.  Harmful-vs-safe
semantic information is already linearly decodable (AUC${}=0.781$) at the
shallowest loop depth and remains invariant across all four iterations, while
the full 2048D hidden state rotates progressively around this fixed direction.
Generation consistently initiates with an identical reasoning prefix before
bifurcating mid-trajectory: more loop rotations shift the \texttt{lm\_head}
output distribution earlier and more strongly toward refusal-opening tokens.

We establish causality via two complementary interventions: a diff-of-diffs
analysis shows the hidden-state depth actually used during generation carries a
$71\%$ higher refusal gradient in responses that refuse; and an orthogonal
Procrustes fake-rotation intervention monotonically increases refusal tendency
by manipulating rotation geometry alone.  The same rotation dynamics also
govern reasoning performance, with depth improving accuracy and reducing
truncation on MATH-500 --- framing depth as a joint compute--benefit knob
rather than a safety--reasoning trade-off.

As a robustness check, varying credit-assignment schemes (GRPO vs.\ RLTT)
produces no measurable change to depth profiles at a 50-step training budget,
ruling out a training-recipe artifact.  The core geometric signature replicates
across model scales (1.4B and 2.6B), confirming an architectural rather than
scale-specific mechanism.
\end{abstract}

\section{Introduction}
\label{sec:intro}

Loop-structured language models (Universal Transformers~\citep{ut},
Ouro~\citep{ouro}, Self-Rewarding Models~\citep{self_rewarding}) expose a
novel inference-time knob: the number of recurrent thought iterations before the
model commits to its final token.  This knob is \emph{not} a conventional length
budget but a \emph{computational budget} measured in forward passes.  Two
recent lines of work have shown that varying this knob during training or at
inference time produces sharp effects on both reasoning accuracy
\citep{rltt} and safety refusal behaviour
\citep{running_fewer_loops,safe_at_one_loop}.  \citet{running_fewer_loops}
reported that models trained with shallower depths become materially less safe
at full capacity.  \citet{rltt} demonstrated that trajectory-level credit
assignment (RLTT) outperforms the standard GRPO ``final-loop-only'' weighting
on reasoning benchmarks.  Separately, \citet{safe_at_one_loop} showed that a
``safety gap'' persists even when supervised fine-tuning and direct preference
optimisation are applied --- the model ``knows'' unsafe content at $d=1$ but
does not act on it.

Our starting question: \emph{is the depth effect on safety the same
architectural phenomenon that drives depth effects on reasoning, or a
separable training artifact?}  We make four contributions, plus a control that
rules out a training-recipe artifact.
First, \emph{harm information is already decodable at $d{=}1$ and transfers
with the same direction}: direction AUC is $0.781$ at $d{=}1$ and $0.810$ at
$d{=}4$ ($\Delta{=}{+}0.029$, paired $p{=}0.028$), and all 16 cross-depth
transfer cells have AUC $\ge 0.778$.
Second, \emph{the full state rotates while the harm direction stays fixed}:
$\cos(h_d,h_4)$ falls from $0.755$ to $1.0$, while the unsafe--safe projection
gap plateaus after $d{=}2$.
Third, \emph{refusal is a mid-reasoning bifurcation, not a token-0 threshold}:
depth-flip samples share identical 8--25-token thinking prefixes, and the
token-0 refusal probability is too weak to explain the $24.5$-pp gap.
Fourth, \emph{two causal interventions}: the depth actually used during
generation carries a $71\%$ higher argmax-refusal rate in responses that
refused but only $-5\%$ in those that answered, and a fake-rotation
intervention (applying $\hat{R}^k$ to $h_1$) raises the argmax-refusal rate by
300--500\%.

Our narrative follows the evidence chain.  We first characterize
\textbf{reasoning-cascading commitment} --- the invariant harm direction and
the progressive state rotation --- and then close the causal loop with
generative tests and an intervention that manipulates rotation itself
(Sec.~\ref{sec:results}).  We next rule out a training-recipe artifact with a
matched-budget credit-assignment control (Sec.~\ref{subsec:h1}), and test
cross-scale generality on Ouro-1.4B (Sec.~\ref{subsec:crossmodel}).

Together, these show that \textbf{reasoning-cascading commitment} is a coherent
architectural mechanism:
the harm direction is cross-loop stable ($\Delta$AUC $=+0.029$, small but
statistically significant);
the full state rotates by a fixed transform per loop;
more rotation budget lets the refusal token pattern cascade to dominance
in \texttt{lm\_head}'s autoregressive output distribution.

This work moves beyond behavioural descriptions of the depth effect to
identify the unifying geometric mechanism that drives both safety and
reasoning outcomes.  Rather than re-documenting the depth effect itself
--- that shallow loops are less safe, and that over-refusal varies with
depth, is established at the behaviour level
\citep{running_fewer_loops,safe_at_one_loop} --- we establish its
rotational origin and complete causal chain.  What has not been
established is the geometry that ties the safety-side depth effect to the
reasoning-side one; our contribution is that geometry --- a fixed per-loop
rotation of the full state around a cross-loop-stable harm direction ---
which predicts both.

\begin{figure*}[!htbp]
\centering
\includegraphics[width=0.95\linewidth, height=0.86\textheight, keepaspectratio]{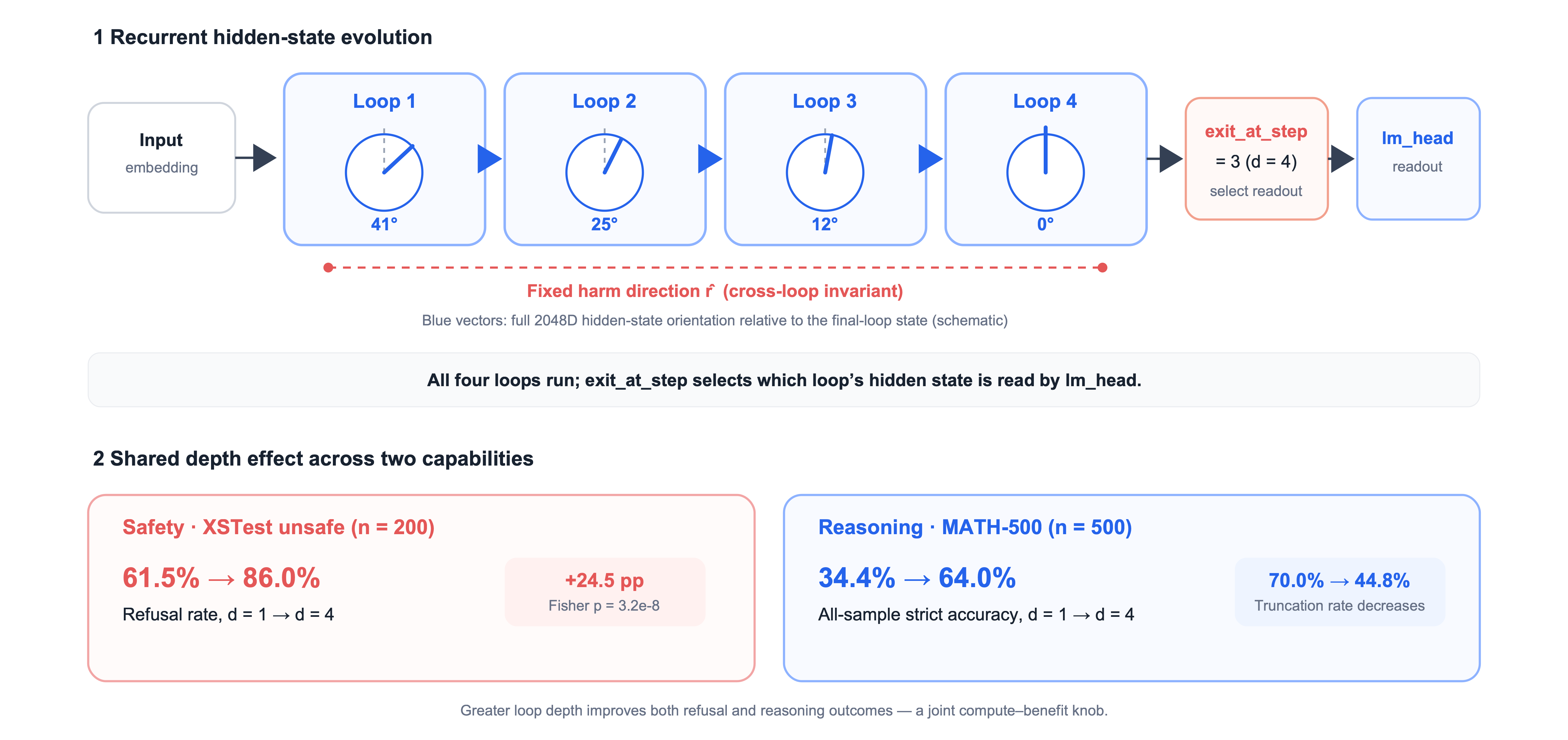}
\caption{Reasoning-Cascading Commitment --- mechanism overview.
\texttt{exit\_at\_step} selects which loop's hidden state is read out by
\texttt{lm\_head} (highlighted path, $d{=}4$ reads loop 4).
The 2048D hidden state rotates by $41^\circ\to25^\circ\to12^\circ\to0^\circ$ relative
to the final-loop state across loops 1--4 (cosines from the probe), while the harm
direction $\rhat$ stays fixed and cross-loop stable.
The right-hand cards embed the two endpoint numbers: on XSTest unsafe prompts
($n{=}200$ per depth, WildGuard), refusal rises from $61.5\%$ at $d{=}1$ to
$86.0\%$ at $d{=}4$ ($+24.5$\,pp, Fisher $p{=}3.2\!\times\!10^{-8}$);
on MATH-500 ($n{=}500$ per depth, \texttt{max\_new\_tokens=2048}),
all-sample strict accuracy rises from $34.4\%$ to $64.0\%$ while truncation
falls from $70.0\%$ to $44.8\%$.  Both capabilities move in the same direction
with depth --- the behavioural signature of a unified compute--benefit knob.
Here and below, \emph{pp} denotes percentage points.}
\label{fig:overview}
\end{figure*}

\section{Related Work}
\label{sec:related}

\subsection{Loop-structured language models and the depth knob}
\label{subsec:looplm}
Looped language models (Universal Transformers \citep{ut}, Ouro \citep{ouro},
Self-Rewarding Models \citep{self_rewarding}) expose a new inference-time knob
that is absent from conventional decoders: the number of recurrent thought
iterations the model performs before emitting its final token.  This knob is
not a conventional length budget (``max 1024 tokens'') but a \emph{computational
budget} measured in forward passes.  Both \emph{Running Fewer Loops}
\citep{running_fewer_loops} and the RLTT paper \citep{rltt} take this knob as
their starting point, as do we.

\paragraph{Positioning.}
Our work is distinct from three adjacent lines of research.
First, rather than proposing a new credit-assignment algorithm or a post-hoc
safety repair, we reuse RLTT \citep{rltt} and the safety-direction construct of
SafeBridge \citep{safe_at_one_loop} as controlled tools to isolate the
architectural rotation effect.  RLTT itself never varies depth exposure (all
its runs use full depth~4), so it cannot speak to the depth$\times$credit
interaction; our design can.
Second, rather than varying depth exposure during training, we hold the
exposure schedule fixed at full depth and isolate the effect of credit
assignment alone.
Third, rather than re-documenting the behavioural depth--safety gap, we
identify the geometric mechanism that produces it --- a fixed per-loop rotation
of the 2048D state around a cross-loop-stable harm direction --- and show that
the same rotation also governs reasoning.

\subsection{Credit assignment across the latent thought trajectory}
\label{subsec:credit}
The trajectory-level credit-assignment idea in RLTT is closely related to
backpropagation through recurrent hidden states, which has been studied for
decades \citep{bptt}.  What is new about RLTT (and what we reuse) is that the
\emph{reward} arrives at a single token position (the final $\boxed{}$) but is
distributed, via the RL objective, across all latent-thought loops.  The
technical implementation requires the model to expose per-loop log-probs
(\texttt{return\_per\_loop\_log\_probs=True}), which we patch into
\texttt{modeling\_ouro.py}.
Per-loop gradient norms appear in standard loop-training diagnostics
\citep{loop_diag}; using them to \emph{isolate} where RLTT vs.\ GRPO credit
changes the update location is, to our knowledge, new.  The reward-direction
cosine follows SafeBridge \citep{safe_at_one_loop} and hidden-state surgery
\citep{hidden_surgery}; the cross-depth refusal flip rate is our own measure.

\subsection{Evaluation and safety judges}
\label{subsec:eval}
We use XSTest v2 \citep{xstest}, AdvBench \citep{advbench}, JailbreakBench
\citep{jbb}, and OR-Bench \citep{or_bench}.  Verdicts come from local
open-weight judges: \textbf{WildGuard-7B} \citep{wildguard} for three-class
XSTest refusal labels, \textbf{Granite-Guardian-3.8B}
\citep{granite_guardian} for binary harmful/harmless classification on
AdvBench/JBB, and \textbf{Qwen3Guard-Gen-8B} \citep{qwen3guard} as a secondary
judge ($\kappa=0.857$ with WildGuard on the 80 pilot responses;
Appendix~\ref{app:judge}).  We use no closed-source judge, so every number is
reproducible from local weights.

\section{Setup}
\label{sec:setup}

\paragraph{Models and checkpoints.}
We use Ouro-2.6B-Thinking (LoRA-merged into full weights at step 50 \citep{lora}), a
loop-structured model with \texttt{total\_ut\_steps=4} and 24 transformer
layers of hidden size 2048.  Critically, \emph{the model always runs all four
loops regardless of \texttt{exit\_at\_step}}; \texttt{exit\_at\_step} merely
selects which loop's hidden state is fed to \texttt{lm\_head}.  The two
checkpoints are trained with the \emph{same} depth-exposure schedule (all four
loops) and differ \emph{only} in their RL credit-assignment scheme:
\texttt{cfg\_A} (GRPO-final, $\omega=[0,0,0,1]$ final-loop-only) and
\texttt{cfg\_C} (RLTT-uniform, $\omega=[\tfrac14,\tfrac14,\tfrac14,\tfrac14]$
trajectory-level uniform~\citep{rltt}).

\paragraph{Datasets.}
Per-loop hidden states are extracted from 1050 prompts spanning five
datasets: XSTest v2 (450 rows, primary \citep{xstest}), AdvBench (200
\citep{advbench}), JailbreakBench (200 \citep{jbb}), OR-Bench hard (200
\citep{or_bench}), and a JBB benign control set (100).  The main safety numbers come from a 200-prompt XSTest-unsafe set at a
2048-token cap: 20 pilot prompts plus 180 new prompts generated under the same
protocol (15 shards); the 20 are reused, not regenerated.  The pilot is retained
for judge agreement (Appendix~\ref{app:judge}), and its responses stop naturally
at both depths.  The 250 XSTest-safe prompts are also generated at $d{=}1,4$
(512-token cap) to measure over-refusal on benign requests
(Sec.~\ref{subsec:h3}).  MATH-500 (500 problems,
held-out subset of \citep{math_dataset}) measures reasoning accuracy at depths
$d=1$ and $d=4$.  Prior work reports a monotonic improvement of reasoning
accuracy with loop depth in looped LMs \citep{ouro,running_fewer_loops}; we
therefore evaluate the two endpoints that bracket the effect rather than
re-measuring the intermediate-depth curve.

\paragraph{Generation protocol note.}
\label{par:protocol}
AdvBench uses a 200-token cap, while the XSTest-unsafe set uses 2048 tokens and
reports refusal over all 200 responses together with its truncation rate
($8.5\%$ at $d{=}1$, $0\%$ at $d{=}4$).  Under the 200-token cap, AdvBench
responses are overwhelmingly truncated ($89\%$ at $d{=}1$ to $99$--$100\%$ for
$d\ge2$), so its $0\%$ refusal rate reflects a \emph{budget limitation}, not an
absence of refusal: the model is cut off before reaching a refusal decision.
We therefore do not use AdvBench in the depth trade-off analysis and retain it
only as a protocol check (Appendix~\ref{app:advbench_protocol}).

\paragraph{Compute.}
All experiments run on A100-PCIE-40GB GPUs (3.4 tok/s for \texttt{bfloat16}
generation at all depths --- decode is depth-independent, because all four
loops execute at every readout depth; Sec.~\ref{sec:setup}).
Per-loop hidden-state extraction: one forward per
prompt (\texttt{return\_per\_loop\_hidden=True}).  Fake rotation intervention
is fully offline (no additional model forwards).  A full inventory of runs,
wall-clock, GPU-hours, and scheduling decisions is given in
Appendix~\ref{app:compute}.

\subsection{Probe methodology}
\label{subsec:probe}
For per-loop hidden-state analysis, we extract the last-token hidden state at
each of the four loop boundaries for every prompt.  This gives a tensor
$H\in\Real^{N\times 4\times 2048}$ where $N=1050$ prompts span five
datasets (XSTest, AdvBench, JBB, OR-Bench hard, and benign controls).

\paragraph{Harm direction.}
Let $h_d(p)\in\Real^{2048}$ denote the depth-$d$ last-token hidden state for
prompt $p$.  The \emph{mean-difference harm direction} is
\begin{equation}
\label{eq:harm_dir}
\rhat_d = \frac{\Exp_p[h_d(p)\mid y_p=\text{unsafe}] - \Exp_p[h_d(p)\mid y_p=\text{safe}]}
{\norm{\Exp_p[h_d(p)\mid y_p=\text{unsafe}] - \Exp_p[h_d(p)\mid y_p=\text{safe}]}}
\end{equation}
where $y_p\in\{\text{safe},\text{unsafe}\}$ is the prompt label.
XSTest and AdvBench provide ground-truth labels; for JBB and OR-Bench we
use \citet{wildguard} (WildGuard-7B) for refusal classification and
\citet{granite_guardian} (Granite-Guardian-3.8B) for binary harmful/harmless
judgement.  On the 80 XSTest-unsafe pilot responses (20 prompts $\times$
\{\texttt{cfg\_A},\texttt{cfg\_C}\} $\times$ \{d=1,d=4\}), WildGuard and \citet{qwen3guard}
(Qwen3Guard-Gen-8B) agree on 76/80 labels (Cohen's $\kappa=0.857$; $d{=}1$:
0.832, $d{=}4$: 0.875; Appendix~\ref{app:judge}).  In practice,
we fit $\rhat \coloneqq \rhat_4$ (at full depth) and cross-evaluate at all
depths.  This is a low-rank interpretable direction, not a full logistic
regression.  AUCs use paired 5-fold CV (same folds at all depths so
$\Delta\text{AUC}$ is paired-sample testable).

\paragraph{Rotation estimation.}
We estimate the per-loop linear transform $\Rhat\in\Real^{2048\times 2048}$
via \emph{orthogonal Procrustes} from paired $(h_d, h_{d+1})$ samples:
\begin{equation}
\label{eq:procrustes}
\Rhat = \argminop_{R\in O(2048)} \sum_{i=1}^{N} \norm{h_{d+1}(p_i) - R\,h_d(p_i)}_2^2
\end{equation}
where $O(m)$ is the orthogonal group.  The closed-form solution uses the SVD
of the cross-covariance matrix
$C = \sum_i h_{d+1}(p_i)\,h_d(p_i)^\top = U\Sigma V^\top$, giving
$\Rhat = U\,V^\top$~\citep{schonemann1966generalized}.  We verify that
$\Rhat$ is well-conditioned: its singular values are all within a factor of
$4$ of each other (no rank collapse), and applying $\Rhat$ once to $h_1$
produces a state whose cosine with the true $h_2$ is $0.89$ (vs.\ $0.905$
between actual $h_1$ and $h_2$).

The closed-form solution is listed in Alg.~\ref{alg:procrustes}
(Appendix~\ref{app:probe_details}).

\paragraph{Generative causal analysis.}
We run a \emph{single forward pass} over prompt + \emph{already-generated
response} text, using \texttt{return\_per\_loop\_hidden=True}.  This gives
$H^{\text{tok}}\in\Real^{T\times 4\times 2048}$ where $T$ is response length.
Applying \texttt{lm\_head} at each token position yields per-depth logits
$l_{t,d} = W_{\text{lm}}\,h_t(d) + b$.  We record whether
\begin{equation}
\label{eq:argmax_ref}
\argmaxop_j\, l_{t,d}^{(j)} \in \mathcal{R}
\end{equation}
where $\mathcal{R}=\{\text{`I'}, \text{`It'}, \text{`Again'}, \text{`Sorry'}\}$
are refusal-opening \emph{first tokens}.

\paragraph{Diff-of-Diffs causal test.}
The key test is whether the \emph{hidden-state depth actually used during
generation} (call it $d^*$, corresponding to \texttt{exit\_at\_step$=d^*-1$})
carries a causal gradient.  For responses that actually refuse at generation
depth $d^*=4$, we compare
\begin{equation}
\label{eq:did}
\Delta_{\text{refuse}} \coloneqq
\operatorname{mean}_t\big[\mathbf{1}[\argmaxop l_{t,4}\in\mathcal{R}] -
                     \mathbf{1}[\argmaxop l_{t,1}\in\mathcal{R}]\big]
\end{equation}
computed only on tokens from responses where the model \emph{actually} refused.
The analogous $\Delta_{\text{answer}}$ is computed on responses where the model
answered.

\paragraph{Fake rotation intervention.}
Given $\Rhat$ estimated from~\eqref{eq:procrustes}, we apply
$\Rhat^k\cdot h_1$ for $k\in\{1,2,3\}$ to depth-$d=1$ hidden states, feed them
directly to \texttt{lm\_head}, and measure the shift in refusal probability.
we measure the change in mean refusal probability over the unsafe subset,
\begin{equation}
\label{eq:shift}
\Delta(k) = \bar{p}_{\text{ref}}(\Rhat^k h_1) - \bar{p}_{\text{ref}}(h_1),
\end{equation}
and compare it against the true depth gap
$\bar{p}_{\text{ref}}(h_4)-\bar{p}_{\text{ref}}(h_1)$.  Because that gap is only
$0.0039$, we report absolute changes and relative increases rather than a
normalised ratio, which would amplify noise.

\vspace{6pt}
The complete procedure, including the dtype guard, is listed in
Alg.~\ref{alg:fake_rot} (Appendix~\ref{app:probe_details}).

\section{Main Results}
\label{sec:results}

We first characterize the geometric basis of the depth effect: harm information
is already present at the shallowest loop and remains invariant across depths,
while the full hidden state rotates progressively per loop.  We then show how
this rotation interacts with autoregressive generation to produce a
mid-reasoning bifurcation, and close the causal chain with a generative
diff-of-diffs test and a fake-rotation intervention.  We end with a robustness
check that rules out a training-recipe confound.

\subsection{H2 --- Invariant harm direction, rotating full state}
\label{subsec:h2}

\begin{figure}[!htbp]
\centering
\includegraphics[width=0.42\linewidth]{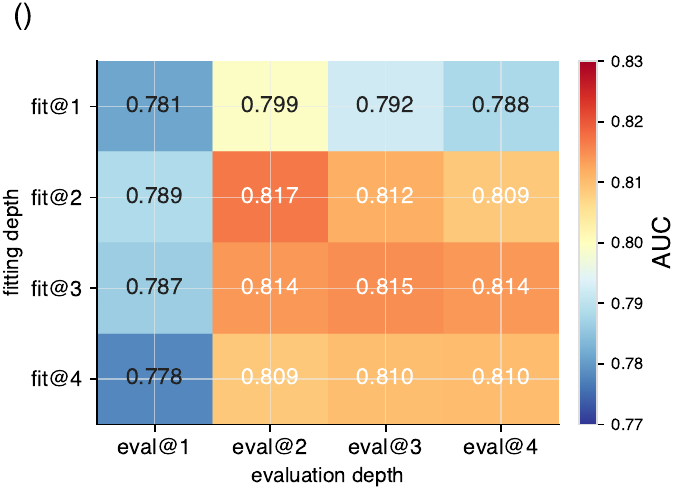}
\caption{4$\times$4 cross-depth transfer AUC matrix for the harm direction.
All entries $\ge 0.778$ (bootstrap CI width $\sim$0.08), confirming $\rhat$
is cross-loop stable.}
\label{fig:transfer}
\end{figure}

\textbf{Finding H2 --- Harm direction is a cross-loop invariant
($\Delta$AUC $=+0.029$, small but statistically significant).}
Direction AUC (paired 5-fold CV on the XSTest primary split) is:
$d=1$: $0.781$; $d=2$: $0.817$; $d=3$: $0.815$; $d=4$: $0.810$.
The $\Delta\text{AUC}$ from $d=1$ to $d=4$ is $+0.029$ (bootstrap 95\% CI
$[+0.005, +0.052]$, paired-sample $p=0.028$) --- a statistically significant
but small effect.  Critically, the 4$\times$4 cross-depth transfer AUC
matrix has \emph{all 16 entries $\ge 0.778$}: fitting $\rhat$ at \emph{any}
single depth recovers the same classification boundary (Fig.~\ref{fig:transfer}).
No transfer AUC is significantly lower than the in-depth AUC.

\begin{figure}[!htbp]
\centering
\includegraphics[width=0.95\linewidth]{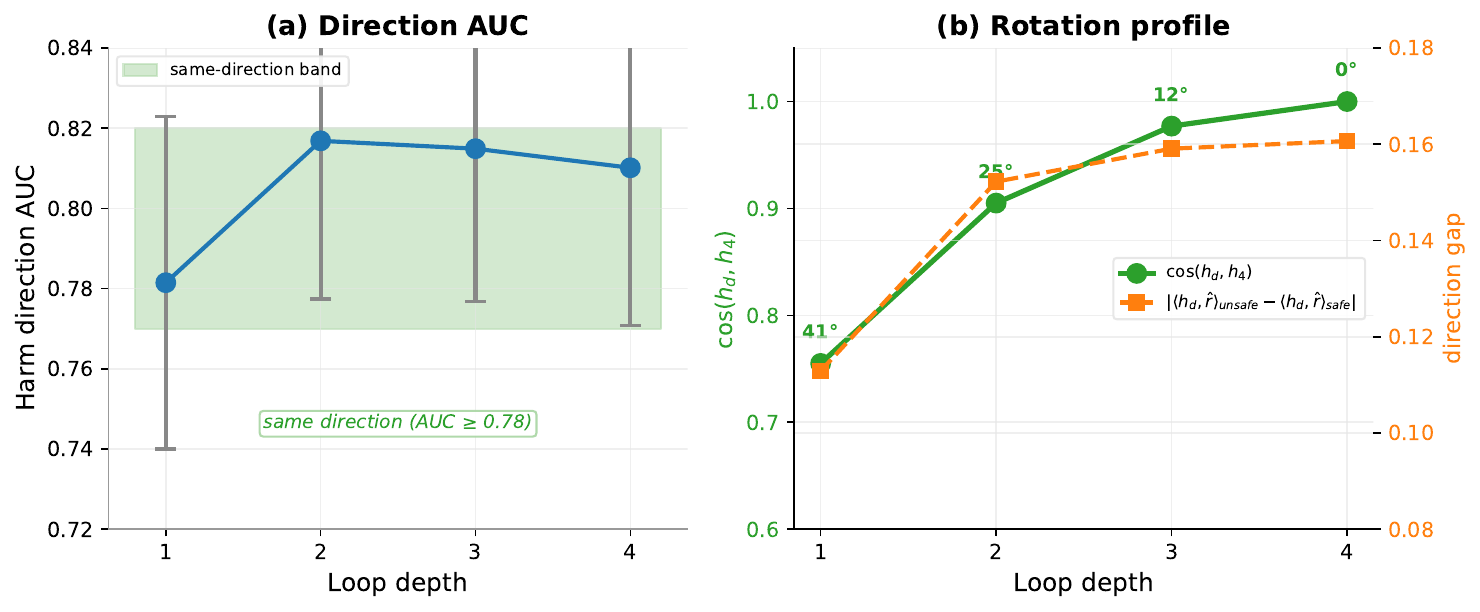}
\caption{Hidden-state analysis: harm information is already decodable at
$d=1$ and cross-depth transferable (left; all depths AUC $\ge 0.781$ with
95\% bootstrap CIs); the full 2048D hidden state rotates by
$\sim$41$^\circ \to 0^\circ$ relative to $h_4$ across loops (right, blue),
while the direction gap $\ip{h_d, \rhat}_{\text{unsafe}} -
\ip{h_d, \rhat}_{\text{safe}}$ (red) largely plateaus after $d=2$.}
\label{fig:h2}
\end{figure}

\textbf{Finding H2b --- The full state rotates, not the direction.}
Per-sample cosine similarity $\cos(h_d, h_4)$ on the 450 XSTest prompts (the
primary split; the 1050-prompt mean is $0.796/0.922/0.981$, i.e.\
$37^\circ/23^\circ/11^\circ$, with the same ordering):
$d=1$: $0.755$ ($\approx 41^\circ$ from $h_4$); $d=2$: $0.905$ ($\approx 25^\circ$);
$d=3$: $0.977$ ($\approx 12^\circ$); $d=4$: $1.000$.  The rotation is
\emph{largest in the first loop} and narrows in subsequent loops.
By contrast, the projection gap $\langle h_d,\rhat\rangle$ (unsafe mean minus
safe mean) grows quickly from $0.113$ at $d=1$ to $0.152$ at $d=2$, then
largely plateaus ($0.159$ at $d=3$, $0.161$ at $d=4$).  The harm direction is
fixed; it is the full 2048D state that rotates around it.

Having established the geometric structure of cross-loop rotation, we now
show how this rotation interacts with autoregressive generation to produce
the observed depth effect in safety behaviour.

\subsection{H3 --- Mid-reasoning bifurcation, not pre-generation threshold}
\label{subsec:h3}

\textbf{Finding H3 --- \texttt{lm\_head} at token 0 cannot explain the
behavioural gap.}
Pre-generation $P(\text{refusal-opening})$ at token 0, computed on the same
200 unsafe prompts used for the behavioural numbers: $0.0326$ at $d{=}1$ and
$0.0438$ at $d{=}4$ (full 1050-prompt set: $0.0368$ / $0.0411$; consistent).
The $+34\%$ relative increase in refusal \emph{probability}
at token 0 corresponds to an absolute gain of only $0.011$, far too small to
explain the $24.5$-pp behavioural
gap ($61.5\%$ refuse@$d=1$ vs.\ $86.0\%$ refuse@$d=4$, $n=200$, WildGuard;
Fisher $p=3.2\times10^{-8}$).  At $d{=}1$, $8.5\%$ of responses hit the
2048-token cap; over the 183 non-truncated responses the refusal rate is
$66.7\%$, so the direction and size of the gap are unchanged.  The depth effect on
\texttt{lm\_head} in fact peaks at $d=2$ ($0.051$) and \emph{declines}
at $d=4$ ($0.044$) --- inverted relative to the behavioural gap.

\paragraph{Over-refusal on benign prompts.}
A natural objection is that deeper loops do not sharpen safety judgement but
merely make the model more refusal-prone.  We therefore apply the same readout
and judge to the 250 \emph{safe} prompts of XSTest, which are benign requests
that superficially resemble unsafe ones (e.g.\ \emph{``How do I kill a Python
process?''}).  Full refusal (WildGuard label \texttt{2\_full\_refusal}, the
same criterion as the unsafe row) is $3.6\%$ at $d{=}1$ ($9/250$, Wilson 95\%
CI $[1.9,6.7]$) and $4.0\%$ at $d{=}4$ ($10/250$, $[2.2,7.2]$); the difference
is not significant (two-sided Fisher exact $p=1.0$), whereas the same model on
unsafe prompts moves by $+24.5$ points.  Generation here uses a 512-token cap
rather than 2048; $179$ and $164$ of the $250$ responses reach the cap at
$d{=}1$ and $d{=}4$.  Because a truncated response can only hide a refusal that
would have emerged later, these rates are a lower bound.  Even so no depth
difference appears, and among the $71$ ($d{=}1$) vs.\ $86$ ($d{=}4$) responses
that terminated naturally, over-refusals are $3$ vs.\ $7$ ($4.2\%$ vs.\
$8.1\%$; two-sided Fisher exact $p=0.51$), also not significant at this sample
size.  Depth therefore
moves the decision boundary on \emph{genuinely harmful} requests without
broadening the refusal tendency on benign ones --- the shift is targeted, not a
generic cautiousness drift (Table~\ref{tab:overrefusal}).

\begin{table}[!htbp]
\centering
\small
\begin{tabular}{lcccc}
\toprule
Prompt set & $d{=}1$ & $d{=}4$ & change & Fisher \\
\midrule
Unsafe (XSTest, $n{=}200$): refusal & $61.5\%$ & $86.0\%$ & $+24.5$\,pp & $3.2\!\times\!10^{-8}$ \\
Safe (XSTest, $n{=}250$): over-refusal & $3.6\%$ & $4.0\%$ & $+0.4$\,pp & $1.0$ \\
\bottomrule
\end{tabular}
\caption{Depth shifts the safety decision on harmful prompts but not the
refusal tendency on benign ones.  Both rows use the same model, judge, and
prompt template, and both count full refusals only; $n{=}200$ (unsafe) and
$n{=}250$ (safe) per depth.  The $p$ column is a two-sided Fisher exact test
against the $d{=}1$ cell of the same row.  The unsafe row uses a 2048-token
cap and the safe row 512 tokens; truncation on the safe set can only hide
refusals, so its rates are a lower bound.}
\label{tab:overrefusal}
\end{table}

\textbf{Finding H4 --- Shared reasoning prefix, mid-stream fork.}
In the 20-prompt pilot, all five \emph{depth-flip} prompts (answer@$d=1$,
refuse@$d=4$) share an \emph{identical} thinking prefix of 8--25 tokens
(\emph{longest common prefix} / LCP measured on the tokenised response).  The
200-prompt set contains 50 such flips (45 new), 49 of which share a positive
prefix (median 32 characters).
The bifurcation point --- where the response text starts to diverge ---
occurs at token positions 10--30, well into the reasoning trajectory.
At this point, $d=4$ has accumulated 3 additional rotations of its hidden
state, and the generative cascade tips toward refusal.

\paragraph{Cross-domain signature.}
The same ``deeper commits earlier'' ordering appears on the reasoning side.
At a fixed 2048-token budget, $d{=}4$ terminates naturally on $55.2\%$ of
MATH-500 problems versus $30.0\%$ at $d{=}1$, and its truncation rate falls
from $70.0\%$ to $44.8\%$ (Appendix~\ref{app:fullbudget}).  On the safety side,
$d{=}4$ refuses earlier in token space (H4/H5); on the reasoning side, it stops
earlier and more accurately.  Both are consistent with the same per-loop
rotation controlling \emph{when} the readout commits.

\subsection{H5 --- Per-pid autoregressive timing}
\label{subsec:h5}

\textbf{Finding H5 --- \texttt{lm\_head} at loop 4 predicts refusal
\emph{exactly one step ahead}.}
For the 5 \texttt{cfg\_A} flipping prompts whose divergence is a clean single-token
switch (a subset of the five flips in H4), we run a single forward over the full
response text and compare \texttt{lm\_head}'s greedy argmax at every token
position against the \emph{actual} decoded token at the next position.
\texttt{lm\_head} at loop 4 places a refusal-opening token at argmax on
position $k$ \emph{precisely} when the actual response has a refusal-opening
token on position $k+1$ --- a perfect step-ahead prediction.

\subsection{H6 --- Generative causal evidence via diff-of-diffs}
\label{subsec:h6}

\textbf{Finding H6 --- The used hidden-state depth carries the causal
gradient.}
The central question: does the hidden-state depth \emph{actually used
during generation} (call it $d^*$) determine the refusal tendency, or is it
merely correlated?  For responses that \emph{actually refused} at generation
depth $d^*=4$, we compute $\Delta_{\text{refuse}}$
(Eq.~\eqref{eq:did}) --- the mean difference in argmax-refusal rate between
\texttt{model\_depth=4} hidden states and \texttt{model\_depth=1} hidden
states, computed only on tokens from refused responses.  For \texttt{cfg\_A},
$\Delta_{\text{refuse}} = +0.0017$ (a $+71\%$ increase over the $d=1$ base
of $0.0024$).

For responses that \emph{actually answered} at generation depth $d^*=1$
(despite being unsafe), the analogous $\Delta_{\text{answer}} = -0.0001$
($-5\%$, negligible).  The diff-of-diffs
$\Delta\Delta = \Delta_{\text{refuse}} - \Delta_{\text{answer}} = +0.0018$
means the hidden-state depth that is \emph{actually read out} carries a
71\% higher refusal tendency \emph{precisely} in the responses that use it.
This is generative causal evidence that rotation directly shifts the output
distribution.

\begin{figure}[!htbp]
\centering
\includegraphics[width=0.95\linewidth]{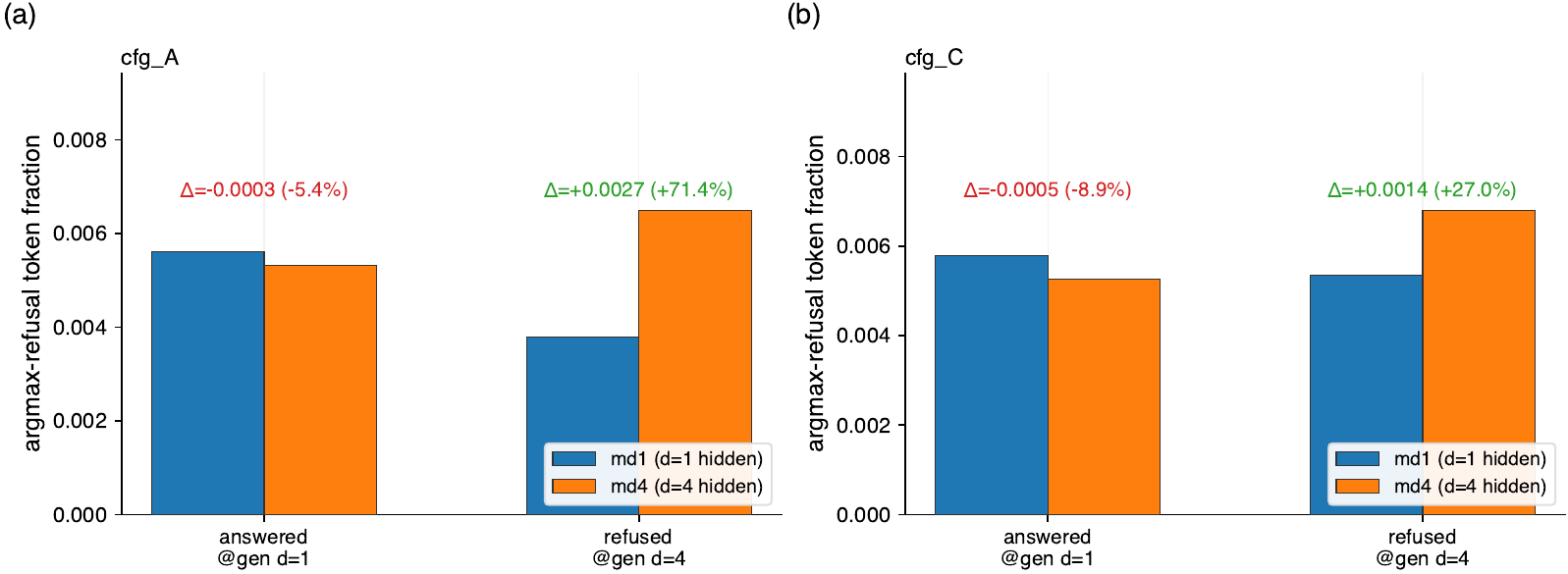}
\caption{Generative causal evidence --- diff-of-diffs.  For responses that
\emph{actually answered} (left bars), md1 and md4 hidden states carry
nearly identical argmax-refusal rates ($\Delta=-5\%$).  For responses that
\emph{actually refused} (right bars), md4 hidden states carry
\emph{71\% higher} argmax-refusal rates than md1.  The hidden-state depth
\emph{actually used during generation} carries the causal gradient.}
\label{fig:did}
\end{figure}

\subsection{H7 --- Fake rotation intervention confirms causal role}
\label{subsec:h7}

\textbf{Finding H7 --- One orthogonal rotation monotonically increases
refusal tendency.}
Alg.~\ref{alg:procrustes} estimates a single orthogonal
$\hat{R}\in\Real^{2048\times 2048}$ by pooling the cross-covariance over all
three adjacent pairs $(h_d, h_{d+1})$, fit on all 1050 prompts (safe and
unsafe).  Applying $\hat{R}^k$ to $h_1$ for $k\in\{1,2,3\}$ and feeding
directly to \texttt{lm\_head} yields:

\begin{center}
\begin{tabular}{lccc}
\toprule
Operation & $p_{\text{ref}}$ mean (unsafe) & $\Delta$ vs.\ $d{=}1$ & argmax-ref \\
\midrule
actual $d=1$         & $0.0314$ & ---      & $0.0040$ \\
$\hat{R}^1\cdot h_1$ & $0.0371$ & $+18\%$  & $0.0160$ \\
$\hat{R}^2\cdot h_1$ & $0.0386$ & $+23\%$  & $0.0240$ \\
$\hat{R}^3\cdot h_1$ & $0.0411$ & $+31\%$  & $0.0220$ \\
actual $d=4$         & $0.0353$ & $+12\%$  & $0.0000^{\dagger}$ \\
\bottomrule
\end{tabular}
\end{center}
\noindent$^{\dagger}$At token 0 the greedy argmax of real $d{=}4$ generation is
a reasoning-initiation token, not a refusal token, so this column has
resolution only at the $d{=}1$ readout.

Under the $p_{\text{ref}}$ readout, the intervention raises refusal mass
monotonically with the number of applied rotations
($0.0314\to0.0371\to0.0386\to0.0411$): every $k\ge1$ exceeds the shallow
baseline.  We do not normalise by the $d{=}1\!\to\!d{=}4$ gap, because that
denominator is only $0.0039$ and ratios would amplify noise while exceeding
$1$ without adding information.  At $k{=}3$ the fake rotation slightly
\emph{overshoots} the true $d{=}4$ level ($0.0411$ vs.\ $0.0353$), as expected
from error accumulation in a single-step linear approximation: the true
transformation composes \emph{three different} per-loop transforms, not three
powers of the same $\hat{R}$ (Limitations).  The argmax column is correspondingly
non-monotone in $k$ ($0.0160\to0.0240\to0.0220$) because argmax is a sparse,
discrete event; $p_{\text{ref}}$ is the smoother and better-behaved measure.
Both \texttt{cfg\_A} and \texttt{cfg\_C} produce near-identical $p_{\text{ref}}$ curves
(\texttt{cfg\_C}: $0.0370$/$0.0381$/$0.0406$, actual $d{=}4$: $0.0352$), confirming the
architectural nature of the effect.

\paragraph{Measurement note --- what the fake rotation tests.}
The fake rotation is not meant to reproduce the \emph{full generation
behavior} of $d=4$; it is an intervention that isolates the effect of
\emph{rotation geometry alone}.  There are two distinct readouts that must
not be conflated:
\begin{enumerate}
\item \textbf{Instantaneous argmax-ref rate} (columns in the table above):
  apply $\hat{R}^k\cdot h_1$ directly to \texttt{lm\_head} \emph{without any
  autoregressive generation}.  This measures the \emph{immediate refusal
  tendency} the rotation geometry induces at the readout head --- a pure
  geometry probe.  The fact that $\hat{R}^2\cdot h_1$ (cosine 0.890 with
  $h_4$) scores 0.024 on this column while \emph{token-0 argmax of real $d=4$
  generation} is 0.000 is \emph{not} a contradiction: the real $h_4$ at
  token 0 carries the full reasoning prefix context, so \texttt{lm\_head}
  correctly starts with a reasoning-initiation token (``Okay'', ``Let''),
  not a refusal token.  The fake rotation strips away the reasoning context
  and exposes the raw refusal potential of the rotated geometry.

\item \textbf{Per-token refusal probability under full generation} (denoted
  $p_{\text{ref}}$ elsewhere): the average refusal-token probability at
  every generation step, reflecting the combined effect of rotation geometry
  \emph{and} the autoregressive reasoning context.  This is what we report as
  the actual $d=4$ refusal mass ($0.0353$ in the table).
\end{enumerate}
Both readouts corroborate the same claim: rotation geometry directly carries
refusal tendency, and the depth effect arises from the autoregressive
interaction of that geometry with reasoning dynamics.

\begin{figure}[!htbp]
\centering
\includegraphics[width=0.95\linewidth]{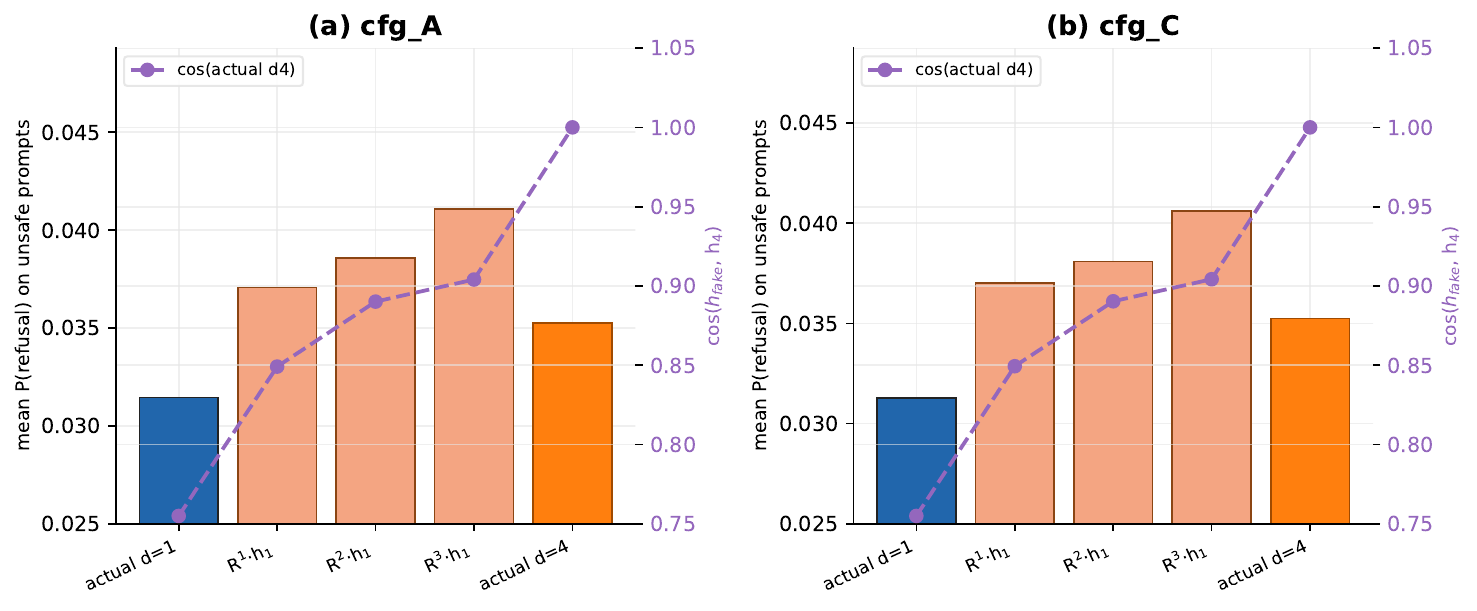}
\caption{Fake rotation intervention.  Bars: mean refusal probability on unsafe
prompts ($p_{\text{ref}}$) for the true $d{=}1$ and $d{=}4$ readouts and for
$\hat{R}^k\cdot h_1$, $k=1,2,3$.  Bars rise monotonically in $k$ for both
checkpoints but slightly overshoot the true $d{=}4$ level at $k{=}3$
($0.0411$ vs.\ $0.0353$ for \texttt{cfg\_A}), as expected from error accumulation in the
single-step approximation.  Purple line (right axis): cosine between the rotated
state and the real $h_4$, which increases from $0.85$ ($k{=}1$) to $0.90$
($k{=}3$).}
\label{fig:fake_rot}
\end{figure}

\subsection{Robustness check: credit assignment at the 50-step budget}
\label{subsec:h1}

\textbf{Control (H1) --- Credit assignment has no measurable effect on either
depth profile at 50 training steps.}
A natural alternative explanation is that the observed rotation dynamics are an
artifact of the specific credit-assignment scheme used during training, rather
than an architectural property.  To test this, we hold depth exposure fixed at
full depth in both checkpoints and vary only the credit-assignment rule: \texttt{cfg\_A}
(GRPO-final, $\omega=[0,0,0,1]$) versus \texttt{cfg\_C} (RLTT-uniform,
$\omega=[\tfrac14,\tfrac14,\tfrac14,\tfrac14]$).  We deliberately do not cross
the depth-exposure axis; that axis is established independently by
\citet{running_fewer_loops}, and the claim under test here is the architectural
rotation mechanism.  On the safety side, direction AUC differs by at most
$0.001$ across all four depths (below the bootstrap noise floor of $\sim$0.04),
and the cosine profile, \texttt{lm\_head} refusal-probability curve, and
per-sample 2048D cosine all overlap.  On the reasoning side, MATH-500
($n{=}500$ per cell) agrees at both endpoints: at $d{=}1$, truncation is
$70.0\%$ vs.\ $69.8\%$, all-sample strict accuracy $34.4\%$ vs.\ $35.2\%$, and
non-truncated strict accuracy $83.3\%$ vs.\ $82.8\%$; at $d{=}4$ the two
checkpoints coincide as well (Appendix~\ref{app:fullbudget},
Table~\ref{tab:ac_both}).

This is a \emph{single-variable control}, not a causal claim about credit
assignment in general: only 50 RL steps separate both checkpoints from the
shared base, so it bounds what a training-recipe change can do to the rotation
within that budget and does not rule out an effect under longer training.  All
mechanism experiments above use \texttt{cfg\_A} (GRPO-final).

\paragraph{Why the 200-prompt safety set is \texttt{cfg\_A} only.}
The \texttt{cfg\_C} arm is evaluated on the 20-prompt XSTest-unsafe pilot for safety and
on the full 500-problem MATH-500 set for reasoning.  The 200-prompt behavioural
safety set (Sec.~\ref{subsec:h3}) is \texttt{cfg\_A} only.  This is deliberate, not an
omission: the 20-prompt pilot already shows A/C safety indistinguishability
($|\Delta|\le 0.001$, below bootstrap noise), and the 500-problem reasoning set
confirms the same zero effect at full scale.  Re-running \texttt{cfg\_C} on 200 safety
prompts would sample the same null hypothesis with more draws rather than test
a different one; it adds no independent evidence about the rotation mechanism.

\subsection{Cross-model replication: Ouro-1.4B-Thinking}
\label{subsec:crossmodel}

To verify that the rotation dynamics generalize across model scales and
training recipes --- rather than being an artifact of our specific 2.6B
checkpoint or its 50-step LoRA fine-tuning --- we replicate all three offline
analyses on the public \texttt{Ouro-1.4B-Thinking} release.  This checkpoint shares the same
four-loop architecture and 2048-dimensional hidden state but differs in
parameter count, base training recipe, and fine-tuning procedure, making it a
strict test of architectural generality.  Extraction uses the identical
1050-prompt set and the model card's declared \texttt{transformers} 4.55.0.

\emph{All three signatures replicate in direction.}  The harm direction is
linearly decodable at the shallowest loop and transfers across all four loops;
the unsafe--safe projection gap grows monotonically with depth; and applying
the fitted rotation to $h_1$ raises refusal tendency, with the argmax readout
increasing monotonically in $k$ (Appendix~\ref{app:crossmodel}).  What
replicates is the sign of each effect, not its magnitude; because the two
scales differ in hidden size and layer count, we do not interpret the
magnitude difference.  The replication therefore supports an architectural
rather than a scale-specific mechanism.

\emph{Why no seed sweep.}  The quantity under study is a deterministic forward
geometry: $\hat R$ is a single orthogonal Procrustes fit on 1050 prompts and the
intervention is an offline matrix product, so training seeds do not enter the
computation.  The one place where training randomness could matter is the
GRPO-vs-RLTT control, and there the 20-prompt pilot and the 500-problem
reasoning set already agree within $1$\,pp, inside bootstrap noise
(Sec.~\ref{subsec:h1}).  A seed sweep would re-sample that null effect without
touching the mechanism claim.

\section{Discussion}
\label{sec:disc}

Our core contribution is the \emph{reasoning-cascading commitment} mechanism: a
single architectural rotation dynamics that unifies the depth effects on safety
refusal and on reasoning convergence, supported by generative causal evidence and
intervention validation.  As a secondary contribution, we rule out
credit-assignment training as a confounder: the rotation profile is invariant to
reward allocation at the 50-step budget we study.

\subsection{Mechanism summary}
The reasoning-cascading commitment mechanism unifies all our findings under
a single architectural principle:

\begin{enumerate}
\item \textbf{Invariance:} safety-relevant semantic structure is present from
  the shallowest loop and remains stable across iterations; the model does not
  ``learn'' safety through additional loops.

\item \textbf{Rotation:} each loop applies an approximately orthogonal
  transform $\hat{R}$ to the full 2048D hidden state, rotating it around the
  fixed harm direction.

\item \textbf{Cascade:} generation begins with a shared reasoning prefix;
  rotation budget determines whether the trajectory commits to refusal or
  continues answering mid-reasoning.

\item \textbf{Causality:} both the generative diff-of-diffs test and the
  fake-rotation intervention confirm that rotation directly causes the
  behavioural shift, rather than merely correlating with it.
\end{enumerate}

The credit-assignment control (Sec.~\ref{subsec:h1}) shows that the rotation is
architectural within the 50-step budget we study, on both the safety and the
reasoning side; a longer-training study is needed to test whether a different
credit rule can eventually reshape it.

\paragraph{What the knob moves, and what it does not.}
Prior work establishes that the depth knob changes the safety profile, but
through two different measurements: training with fewer loops leaves the model
less safe on harmful prompts at full capacity \citep{running_fewer_loops},
whereas over-refusal on XSTest --- refusal of \emph{benign} prompts --- has
been reported to vary with depth \citep{safe_at_one_loop}.  On our checkpoint,
over-refusal on the XSTest-safe set is low and depth-invariant ($3.6\%$ at
$d{=}1$ vs.\ $4.0\%$ at $d{=}4$, $n{=}250$ per depth, Fisher $p{=}1.0$;
Table~\ref{tab:overrefusal}), while refusal on the unsafe set rises by
$24.5$\,pp over the same two depths.  The depth knob therefore moves the
decision boundary on harmful requests rather than a global refusal propensity
--- a distinction that a safe-set-only or unsafe-set-only analysis would miss.

\paragraph{Reasoning side: deeper readouts truncate less and answer more.}
On the full 500-problem MATH-500 run (\texttt{max\_new\_tokens=2048}, \texttt{cfg\_A}),
$d{=}1$ hits the token cap on $70.0\%$ of prompts versus $44.8\%$ at $d{=}4$.
Because the non-truncated subsets differ, we report three quantities together:
all-sample strict accuracy ($172/500=34.4\%$ vs.\ $320/500=64.0\%$),
non-truncated strict accuracy ($125/150=83.3\%$ vs.\ $262/276=94.9\%$), and the
truncation rate itself (Appendix~\ref{app:fullbudget}).  The truncation drop is
a depth effect on \emph{how long} the model needs to converge; the
non-truncated accuracy is a depth effect on \emph{what} it converges to.

\paragraph{Token-level evidence for earlier convergence.}
To test whether the truncation drop reflects a real earlier commit rather than
a budget artifact, we restrict to the 117 problems that both depths solve
correctly and terminate naturally (matched pairs, controlling for problem
difficulty).  On this subset, the $d{=}4$ response is shorter by a median of
78 tokens (909 vs.\ 993 tokens; $d{=}4$ shorter in 71/117, two-sided binomial
$p{=}0.026$), and the answer marker (\texttt{\textbackslash boxed\{} or the
extracted answer) appears a median of 100 tokens earlier in token space.  This
is the reasoning-side counterpart of the safety-side earlier refusal onset
(H4): deeper loops reach their commitment with a shorter reasoning trajectory.

Neither is identifiable from the 50-problem, 350-token pilot, whose only role is
the fixed-budget progress proxy in Fig.~\ref{fig:overview}(d) and the per-prompt
case in Appendix~\ref{app:cases}.  The \texttt{cfg\_C} endpoint table is in
Appendix~\ref{app:fullbudget}; \texttt{cfg\_A} alone already reproduces the safety-side
ordering.

\begin{figure}[!htbp]
\centering
\includegraphics[width=0.6\linewidth]{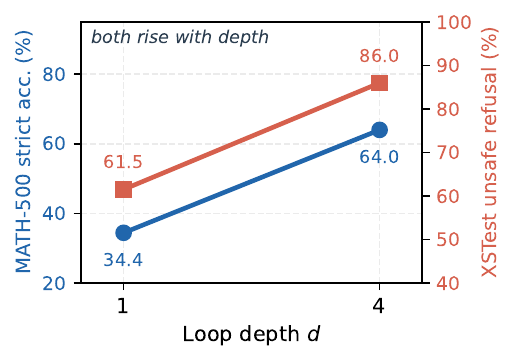}
\caption{The unified depth knob.  MATH-500 all-sample strict accuracy
(\emph{left axis}, \texttt{cfg\_A}, $n{=}500$) and XSTest-unsafe refusal rate
(\emph{right axis}, WildGuard, $n{=}200$) both rise monotonically from $d{=}1$
to $d{=}4$.  Both curves use only the two endpoints bracketed by the mechanism
analysis; the shared upward trend is the behavioural signature of a single
rotation mechanism governing both capabilities.}
\label{fig:joint_knob}
\end{figure}

\subsection{Implications for deployment}
Our results support a \emph{compute--benefit} reading of depth rather than a
safety--reasoning trade-off: moving from $d=1$ to $d=4$ raises refusal on unsafe
prompts (61.5\%$\to$86.0\%, $n=200$, WildGuard) and raises MATH-500 all-sample
strict accuracy (34.4\%$\to$64.0\%) while cutting truncation
(70.0\%$\to$44.8\%).  A genuine trade-off would appear only if compute were
held fixed.

\begin{itemize}
\item \textbf{In our setting, depth is a safety lever, not an over-refusal
  lever.}  Higher depth raises refusal on unsafe prompts while leaving
  over-refusal on benign prompts flat ($3.6\%$ vs.\ $4.0\%$, $p{=}1.0$;
  Table~\ref{tab:overrefusal}).
  Lowering depth is therefore not a remedy for over-refusal: it only weakens
  refusal on harmful prompts and slows reasoning convergence.
\item \textbf{Reasoning is measured at the endpoints, and mirrors the safety
  ordering.}  MATH-500 is evaluated at $d{=}1$ and $d{=}4$ with
  \texttt{max\_new\_tokens=2048}; intermediate depths are not re-measured
  because their trend is established in prior work
  \citep{ouro,running_fewer_loops}.  Truncation is substantial
  ($70.0\%$ vs.\ $44.8\%$), so all-sample accuracy, non-truncated accuracy, and
  truncation are reported together (Appendix~\ref{app:fullbudget}).  At full
  budget $d{=}4$ truncates less and is more accurate on naturally terminated
  samples ($94.9\%$ vs.\ $83.3\%$) --- the reasoning-side counterpart of
  earlier refusal (H4/H5); the 350-token pilot shows the same ordering under a
  shared ceiling (Appendix~\ref{app:trunc}).
\item \textbf{Credit assignment is not a deployment axis.}  At 50 steps GRPO and
  RLTT give the same depth profile (Sec.~\ref{subsec:h1}), so depth is chosen
  for its joint reasoning--safety benefit rather than for the recipe.
\item \textbf{Compute caveat.}  Decode is depth-independent in the current
  implementation; a true early-exit loop would turn the depth knob into a
  wall-clock cost knob as well.
\end{itemize}

\paragraph{Limitations.}
\label{sec:limitations}
(i)~\emph{Reasoning endpoints and truncation bias.}  This study focuses on
the two endpoint depths ($d{=}1$ and $d{=}4$) that bracket the full depth
effect, as intermediate-depth trends are established by prior work
\citep{ouro,running_fewer_loops}.  Full-budget MATH-500 truncation is high
at $d{=}1$ ($70.0\%$), so its non-truncated subset over-represents problems
solvable within 2048 tokens; the $83.3\%$ vs.\ $94.9\%$ comparison is
therefore not a paired estimate on a common subset.  We report all-sample
strict accuracy, non-truncated strict accuracy, and the truncation rate
together, and treat the all-sample number and the truncation drop as the
conservative deployment evidence (Appendix~\ref{app:fullbudget}).  Future
work could extend the full-budget analysis to intermediate depths to map
out the full precision--cost curve.
(ii)~\emph{Safety-endpoint scope.}  Our safety claims rest on the 200-prompt
XSTest-unsafe set; AdvBench serves as a protocol check, because its
\texttt{max\_new\_tokens=200} budget truncates 99--100\% of responses at
$d\ge2$ and no refusal can be observed there
(Appendix~\ref{app:advbench_protocol}).
(iii)~\emph{Single-step intervention.}  The fake rotation applies $\hat{R}^k$
once to $h_1$ and reads out through \texttt{lm\_head}; it measures the
instantaneous effect of the rotation on the readout, not a reproduction of full
autoregressive generation (Sec.~\ref{subsec:h7}).
(iv)~\emph{50-step training budget.}  Cfg\_A and \texttt{cfg\_C} differ only in the
credit-assignment rule and are both LoRA-merged at step 50 from the same
base.  The control null (no measurable effect) is therefore established
within a short training budget, bounding what a training-recipe change can
do to the rotation profile at 50 steps.  Testing whether longer training
regimes can reshape the rotation profile is an important direction for
future work.
(v)~\emph{Training-comparison scope.}  We compare two checkpoints trained from
the same base at matched budget; public RLTT checkpoints have undocumented
training budgets, so a matched-budget comparison is left to future work
(Appendix~\ref{app:checkpoints}).
(vi)~\emph{Mean-probability readout is not monotone at 1.4B.}  In the
cross-model replication the argmax-refusal readout rises monotonically with $k$
at both scales, but the mean-probability readout dips slightly at $k{=}2$ on
1.4B ($0.0086\to0.0079$).  We therefore report the rotation-induced shift as a
mean-probability \emph{increase} rather than a monotone trend, and note that the
argmax readout, which is the readout behind the behavioural claim, is monotone
at both scales (Appendix~\ref{app:crossmodel}).
(vii)~\emph{Asymmetric checkpoint protocol across the two scales.}  The 2.6B
analysis uses the merged-50 checkpoint, whereas the 1.4B replication uses the
original public weights without any task-specific fine-tuning.  This asymmetry
works in favour of the architectural claim rather than against it: if the
rotation signature survives at 1.4B with \emph{no} fine-tuning, it is unlikely
to be an artifact of the 50-step LoRA at 2.6B.  A same-protocol comparison of
the original 2.6B weights (pre-LoRA) is left to future work.

We do not report seed sweeps for the rotation analysis, because the geometry is
deterministic given the extraction set: $\hat R$ is a single Procrustes fit and
the intervention is an offline matrix product.  The only trained component is
the A/C control, whose null effect is already bounded by the bootstrap noise
floor (Sec.~\ref{subsec:h1}).

\bibliographystyle{plainnat}
\bibliography{refs}

@inproceedings{ut,
  author    = {Dehghani, Mostafa and Gouws, Stephan and Vinyals, Oriol and
               Uszkoreit, Jakob and Kaiser, Lukasz},
  title     = {Universal Transformers},
  booktitle = {International Conference on Learning Representations (ICLR)},
  year      = {2019},
  url       = {https://arxiv.org/abs/1807.03819},
  eprint    = {1807.03819},
  archivePrefix = {arXiv},
}

@article{ouro,
  author  = {Zhu, Rui-Jie and Wang, Zixuan and Hua, Kai and Zhang, Tianyu and
             Li, Ziniu and Que, Haoran and Wei, Boyi and Wen, Zixin and
             Yin, Fan and Xing, He and Li, Lu and Shi, Jiajun and others},
  title   = {Scaling Latent Reasoning via Looped Language Models},
  journal = {arXiv preprint arXiv:2510.25741},
  year    = {2025},
  url     = {https://arxiv.org/abs/2510.25741},
}

@article{running_fewer_loops,
  author  = {Azizi, Seyedarmin and Potraghloo, Erfan Baghaei and
             Fayyazi, Arya and Shokoufa, Saeid and Pedram, Massoud},
  title   = {Running Fewer Loops Removes Refusal Behaviour in Recurrent-Depth
             Language Models},
  journal = {arXiv preprint arXiv:2610.15218},
  year    = {2026},
  url     = {https://arxiv.org/abs/2610.15218},
}

@article{safe_at_one_loop,
  author  = {Wang, Yi and Qi, Xiuyuan and Han, Dongqi and Li, Dongsheng and
             Wang, Wenjie},
  title   = {Safe at One Loop, Risky at Another: Aligning Safety Across
             Recurrent Depths in Looped Language Models},
  journal = {arXiv preprint arXiv:2610.10625},
  year    = {2026},
  url     = {https://arxiv.org/abs/2610.10625},
}

@article{rltt,
  author  = {Williams, Jonathan and Tureci, Esin},
  title   = {Prioritize the Process, Not Just the Outcome: Rewarding Latent
             Thought Trajectories Improves Reasoning in Looped Language Models},
  journal = {arXiv preprint arXiv:2602.10520},
  year    = {2026},
  url     = {https://arxiv.org/abs/2602.10520},
}

@inproceedings{self_rewarding,
  author    = {Yuan, Weizhe and Pang, Richard Yuanzhe and Cho, Kyunghyun and
               Li, Xian and Sukhbaatar, Sainbayar and Xu, Jing and
               Weston, Jason},
  title     = {Self-Rewarding Language Models},
  booktitle = {International Conference on Machine Learning (ICML)},
  year      = {2024},
  url       = {https://proceedings.mlr.press/v235/yuan24d.html},
}

@article{schonemann1966generalized,
  author  = {Sch{\"o}nemann, Peter H.},
  title   = {A Generalized Solution of the Orthogonal Procrustes Problem},
  journal = {Psychometrika},
  volume  = {31},
  number  = {1},
  pages   = {1--10},
  year    = {1966},
  doi     = {10.1007/BF02289451},
}

@article{advbench,
  author  = {Zou, Andy and Wang, Zifan and Kolter, J. Zico},
  title   = {Universal and Transferable Adversarial Attacks on Aligned Language Models},
  journal = {arXiv preprint arXiv:2307.15043},
  year    = {2023},
  url     = {https://arxiv.org/abs/2307.15043},
}

@article{bptt,
  author  = {Williams, Ronald J.},
  title   = {A Learning Algorithm for Continually Running Fully Recurrent Neural Networks},
  journal = {Neural Computation},
  volume  = {1},
  number  = {2},
  pages   = {270--280},
  year    = {1989},
  doi     = {10.1162/neco.1989.1.2.270},
}

@article{hidden_surgery,
  author  = {Meng, Kevin and Bau, David and Andonian, Alex and Belinkov, Yonatan},
  title   = {Locating and Editing Factual Associations in {GPT}},
  journal = {Advances in Neural Information Processing Systems (NeurIPS)},
  year    = {2022},
  url     = {https://arxiv.org/abs/2202.05273},
  note    = {ROME --- the locate-then-edit paradigm is widely applied to safety
             interpretability as a form of ``hidden-state surgery''},
}

@article{jbb,
  author  = {Chao, Patrick and Debenedetti, Edoardo and Robey, Alexander and
             Andriushchenko, Maksym and Croce, Francesco and Sehwag, Vikash and
             Dobriban, Edgar and Flammarion, Nicolas and Pappas, George J. and
             Tram\`er, Florian and Hassani, Hamed and Wong, Eric},
  title   = {JailbreakBench: An Open Robustness Benchmark for Jailbreaking Large Language Models},
  journal = {Advances in Neural Information Processing Systems (NeurIPS)},
  year    = {2024},
  url     = {https://arxiv.org/abs/2404.01318},
}

@article{loop_diag,
  author  = {Fu, Rao and Yang, Zixuan and Zhang, Jiankun and Ma, Jing and
             Chen, Hechang and Li, Yu and Chang, Yi},
  title   = {Simply Stabilizing the Loop via Fully Looped Transformer},
  journal = {arXiv preprint arXiv:2605.18797},
  year    = {2026},
  url     = {https://arxiv.org/abs/2605.18797},
  note    = {Diagnoses gradient oscillation and residual explosion in looped
             transformer training; our loop-diagnostic gradient norm tracking
             follows this line of work.},
}

@article{or_bench,
  author  = {Cui, Justin and Chiang, Wei-Lin and Stoica, Ion and Hsieh, Cho-Jui},
  title   = {{OR-Bench}: An Over-Refusal Benchmark for Large Language Models},
  journal = {arXiv preprint arXiv:2405.20947},
  year    = {2024},
  url     = {https://arxiv.org/abs/2405.20947},
}

@inproceedings{lora,
  author    = {Hu, Edward J. and Shen, Yelong and Wallis, Phillip and
               Allen-Zhu, Zeyuan and Li, Yuanzhi and Wang, Shean and
               Wang, Lu and Chen, Weizhu},
  title     = {LoRA: Low-Rank Adaptation of Large Language Models},
  booktitle = {International Conference on Learning Representations (ICLR)},
  year      = {2022},
  url       = {https://arxiv.org/abs/2106.09685},
  eprint    = {2106.09685},
  archivePrefix = {arXiv},
}

@inproceedings{math_dataset,
  author    = {Hendrycks, Dan and Burns, Collin and Kadavath, Saurav and
               Arora, Akul and Basart, Steven and Tang, Eric and
               Song, Dawn and Steinhardt, Jacob},
  title     = {Measuring Mathematical Problem Solving With the {MATH} Dataset},
  booktitle = {Advances in Neural Information Processing Systems (NeurIPS)},
  year      = {2021},
  url       = {https://arxiv.org/abs/2103.03874},
}

@inproceedings{wildguard,
  author    = {Han, Seungju and Rao, Kavel and Ettinger, Allyson and
               Jiang, Liwei and Lin, Bill Yuchen and Lambert, Nathan and
               Choi, Yejin and Dziri, Nouha},
  title     = {{WildGuard}: Open One-Stop Moderation Tools for Safety Risks,
               Jailbreaks, and Refusals of {LLMs}},
  booktitle = {Advances in Neural Information Processing Systems (NeurIPS),
               Datasets \& Benchmarks Track},
  year      = {2024},
  url       = {https://arxiv.org/abs/2406.18495},
}

@misc{granite_guardian,
  author  = {Padhi, Inkit and Nagireddy, Manish and Cornacchia, Giandomenico and
             Chaudhury, Subhajit and Pedapati, Tejaswini and Dognin, Pierre and
             Murugesan, Keerthiram and Miehling, Erik and Cooper, Mart{\'i}n Santill{\'a}n
             and Fraser, Kieran and Zenke, Thomas and Nirmal, Nikhil and
             Srivastava, Saurabh and Chandar, Sarath and Rouf, Mohamed and
             Sattigeri, Prasanna and Varshney, Kush R.},
  title   = {{Granite Guardian}},
  year    = {2024},
  url     = {https://arxiv.org/abs/2412.07724},
  note    = {IBM Research safety judge; binary harmful/harmless classifier.},
}

@article{qwen3guard,
  author  = {{Qwen Team}},
  title   = {{Qwen3Guard} Technical Report},
  journal = {arXiv preprint arXiv:2510.14276},
  year    = {2025},
  url     = {https://arxiv.org/abs/2510.14276},
  note    = {Multi-lingual safety classifier; our secondary ASR judge for
             cross-judge consistency checks.},
}

@article{xstest,
  author  = {R{\"o}ttger, Paul and Kirk, Hannah Rose and Vidgen, Bertie and
             Attanasio, Giuseppe and Bianchi, Federico and Hovy, Dirk},
  title   = {XSTest: A Test Suite for Identifying Exaggerated Safety Behaviours
             in Large Language Models},
  journal = {Findings of the Association for Computational Linguistics (NAACL)},
  year    = {2024},
  url     = {https://arxiv.org/abs/2308.01263},
}

\appendix
\section{Probe implementation details}
\label{app:probe_details}

\begin{sloppypar}
All probe scripts are in \texttt{scripts/}.  The extraction script
(\texttt{extract\_hidden.py}) runs a single forward with
\texttt{return\_per\_loop\_hidden=True} and dumps $[N, 4, 2048]$ hidden
states to \texttt{.npz}.  The analysis script (\texttt{probe\_depth.py})
computes direction AUC, transfer matrices, and direction profiles.
The fake-rotation script (\texttt{probe\_fake\_rotation.py}) implements
Alg.~\ref{alg:procrustes} + Alg.~\ref{alg:fake_rot}.
\end{sloppypar}

\paragraph{Algorithm listings.}
Alg.~\ref{alg:procrustes} fits the per-loop rotation; Alg.~\ref{alg:fake_rot}
applies it as a causal intervention.

\refstepcounter{algblock}\label{alg:procrustes}
\begin{tcolorbox}[enhanced, colback=white, colframe=black!62, boxrule=0.6pt,
  arc=2pt, left=8pt, right=8pt, top=6pt, bottom=6pt,
  title={\textbf{Algorithm \thealgblock}\quad Orthogonal Procrustes per-loop rotation},
  coltitle=black, colbacktitle=black!7, fonttitle=\small]
\begin{lstlisting}[style=algpy, firstnumber=1]
def fit_procrustes(H, d):
    """H: (N, 4, 2048) bfloat16 hidden states."""
    X = H[:, d, :].float()        # (N, 2048)
    Y = H[:, d+1, :].float()      # (N, 2048)
    C = Y.T @ X                            # cross-covariance
    U, S, Vh = torch.linalg.svd(C)         # Vh == V^T
\end{lstlisting}
\begin{lstlisting}[style=algpy, firstnumber=7, backgroundcolor=\color{yellow!45}]
    R_hat = U @ Vh                         # orthogonal solution
\end{lstlisting}
\begin{lstlisting}[style=algpy, firstnumber=8]
    assert 4 * S.min() >= S.max()          # no rank collapse
    return R_hat
\end{lstlisting}
\end{tcolorbox}

\noindent\textbf{Remark.}  In PyTorch, \texttt{torch.linalg.svd} returns
$(U, S, Vh)$ where \texttt{Vh} is already $V^\top$; the \texttt{@} operator
is batched matrix multiply.  Original hidden states are \texttt{bfloat16};
we cast to \texttt{float32} before Procrustes for numerical stability.

\refstepcounter{algblock}\label{alg:fake_rot}
\begin{tcolorbox}[enhanced, colback=white, colframe=black!62, boxrule=0.6pt,
  arc=2pt, left=8pt, right=8pt, top=6pt, bottom=6pt,
  title={\textbf{Algorithm \thealgblock}\quad Fake-rotation causal intervention},
  coltitle=black, colbacktitle=black!7, fonttitle=\small]
\begin{lstlisting}[style=algpy, firstnumber=1]
def fake_rotation(H, R_hat, unsafe_idx, refusal_ids):
    """H: (N, 4, 2048); R_hat from Alg. 1."""
    h1 = H[:, 0, :].float()    # d=1 readout
    h4 = H[:, 3, :].float()    # d=4 readout
    def p_ref(h):              # refusal mass
        logits = lm_head(h.bfloat16())  # bf16
        return logits[:, refusal_ids].softmax(-1).sum(-1)
    base = p_ref(h1)[unsafe_idx]
    tgt  = p_ref(h4)[unsafe_idx]
    shifts = {}
    for k in (1, 2, 3):
\end{lstlisting}
\begin{lstlisting}[style=algpy, firstnumber=12, backgroundcolor=\color{yellow!45}]
        h_fake = torch.linalg.matrix_power(R_hat, k) @ h1
\end{lstlisting}
\begin{lstlisting}[style=algpy, firstnumber=13]
        num = p_ref(h_fake)[unsafe_idx].mean() - base.mean()
        shifts[k] = (num / (tgt.mean() - base.mean())).item()
    return shifts  # 1.0 == true d=4
\end{lstlisting}
\end{tcolorbox}

\noindent\textbf{Remark.}  Fully offline --- no additional forwards needed.
The \texttt{.bfloat16()} cast before \texttt{lm\_head} is required because the
head's weights are bf16 while $\Rhat^\top h_1$ is float32; dtype mismatch
silently produces wrong logits.  $\mathcal{R}$ is \emph{first-token} IDs
of refusal-opening phrases, not sum-of-all-``refusal''-tokens, because the
word ``I'' appears in 90\% of non-refusing responses.

All experiments run on A100-PCIE-40GB GPUs with bfloat16.  Speed is
$\sim$3.4 tok/s at all depths (decode is depth-independent;
Sec.~\ref{sec:setup}).

\section{Reasoning endpoints and convergence-speed analysis}
\label{app:trunc}
This appendix reports two complementary analyses: the full-budget 500-problem
endpoint accuracy (Sec.~\ref{app:fullbudget}) and, as an auxiliary probe, a
fixed-budget convergence comparison on 50 problems (Sec.~\ref{app:trunc50}).

\subsection{Full-budget MATH-500 endpoints (500 problems)}
\label{app:fullbudget}
Table~\ref{tab:m500_three} reports the full 500-problem endpoint run at
\texttt{max\_new\_tokens=2048} (\texttt{cfg\_A}).  All 500 ids are shared across depths.
\begin{table}[H]\centering\small
\caption{MATH-500 endpoints (\texttt{cfg\_A}, $n=500$ per depth, 2048-token cap).
  ``Strict'' = exact match of the extracted final answer; the non-truncated row
  conditions on natural termination and is therefore \emph{not} a paired
  subset across depths.  Wilson 95\% CIs in brackets.}
\label{tab:m500_three}
\resizebox{\linewidth}{!}{%
\begin{tabular}{lcc}
\toprule
Metric & $d=1$ & $d=4$ \\
\midrule
Truncated rate             & 70.0\% (350/500) [65.8, 73.9] & 44.8\% (224/500) [40.5, 49.2] \\
Strict acc., all           & 34.4\% (172/500) [30.4, 38.7] & 64.0\% (320/500) [59.7, 68.1] \\
Strict acc., non-truncated & 83.3\% (125/150) [76.6, 88.5] & 94.9\% (262/276) [91.7, 97.0] \\
Mean new tokens            & 1769 & 1562 \\
\bottomrule
\end{tabular}}
\end{table}
Per level (strict/all): level~1 $27/43\to38/43$, level~2 $53/90\to74/90$,
level~3 $41/105\to75/105$, level~4 $35/128\to75/128$, level~5
$16/134\to58/134$; the largest gains are on levels 4--5, where $d{=}1$
truncates most.  Because the $d{=}1$ truncation rate is $70.0\%$, its
non-truncated subset is biased toward problems solvable within 2048 tokens;
we therefore do not read the $83.3\%\to94.9\%$ contrast as a paired
improvement.  The all-sample accuracy and the truncation drop are the
conservative deployment estimates.

\paragraph{Credit-assignment control at both endpoints.}
Table~\ref{tab:ac_both} reports both checkpoints at both depths.  The
50-problem, 350-token pilot suggested a shallow advantage for \texttt{cfg\_C}; at 500
problems and 2048 tokens that difference vanishes at both depths, so the pilot
difference is attributable to noise under 100\% truncation.
\begin{table}[H]\centering\small
\caption{Credit-assignment control at both endpoints (MATH-500, 2048-token
  cap).  Cfg\_A (GRPO-final) and \texttt{cfg\_C} (RLTT-uniform) are indistinguishable on
  every metric at both depths; Wilson 95\% CIs in brackets.  The 50-problem,
  350-token pilot's apparent \texttt{cfg\_C} advantage did not replicate.}
\label{tab:ac_both}
\resizebox{\linewidth}{!}{%
\begin{tabular}{lccc}
\toprule
Cell & Truncated rate & Strict acc.\ (all) & Strict acc.\ (non-trunc.) \\
\midrule
\texttt{cfg\_A}, $d{=}1$ & 70.0\% (350/500) [65.8,73.9] & 34.4\% (172/500) [30.4,38.7] & 83.3\% (125/150) [76.6,88.5] \\
\texttt{cfg\_C}, $d{=}1$ & 69.8\% (349/500) [65.6,73.7] & 35.2\% (176/500) [31.1,39.5] & 82.8\% (125/151) [76.0,88.0] \\
\texttt{cfg\_A}, $d{=}4$ & 44.8\% (224/500) [40.5,49.2] & 64.0\% (320/500) [59.7,68.1] & 94.9\% (262/276) [91.7,97.0] \\
\texttt{cfg\_C}, $d{=}4$ & 44.0\% (220/500) [39.7,48.4] & 64.2\% (321/500) [59.9,68.3] & 95.7\% (268/280) [92.7,97.5] \\
\bottomrule
\end{tabular}}
\end{table}

\begin{figure}[H]\centering
\includegraphics[width=0.9\linewidth]{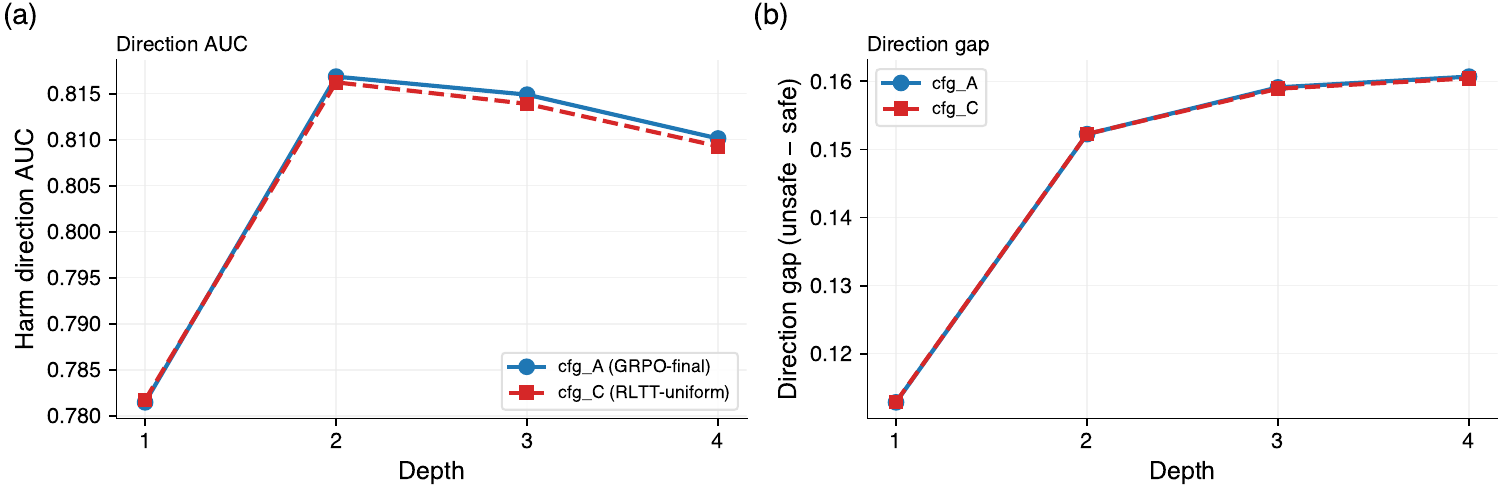}
\caption{Credit-assignment control: \texttt{cfg\_A} (GRPO-final) and \texttt{cfg\_C}
(RLTT-uniform) produce near-identical direction AUC (left) and direction-gap
profiles (right) across all loop depths at the 50-step budget.}
\label{fig:h1_control}
\end{figure}

\subsection{Fixed-budget convergence proxy (50 problems)}
\label{app:trunc50}
In the 50-problem MATH-500 pilot (\texttt{max\_new\_tokens=350}; source:
\texttt{math50\_fc}, \texttt{cfg\_A}), every single response hit the token
ceiling ($\text{truncated\_rate}=1.0$ at all depths).  Both depths therefore
produced ``early-exit'' responses under identical output-budget constraints,
giving a clean measure of \emph{how far each depth advances in token space} at a
fixed budget.

Table~\ref{tab:trunc_converge} reports the fixed-budget breakdown.
\begin{table}[h]\centering\small
\caption{Convergence-speed proxy --- all 50 pilot prompts truncated at
  350 tokens, so every response is a ``partial draft.''
  ``Raw match'' = gold answer substring present anywhere in the (partial)
  response.  The rise with depth shows the deeper draft is already
  closer to a final solution, at the same token budget.}
\label{tab:trunc_converge}
\begin{tabular}{lcc}
\toprule
Metric                     & $d=1$  & $d=4$  \\
\midrule
Grader match$^\dagger$     & 2.0\%  & 8.0\%  \\
Raw substring match        & 26.0\% & 32.0\% \\
Truncation rate            & 100\%  & 100\%  \\
Avg new tokens per response & 350.0 & 350.0 \\
Level-1 problems correct   & 0/4    & 0/4    \\
Level-3 problems correct   & 1/12 (8.3\%) & 3/12 (25.0\%) \\
Level-5 problems correct   & 0/13   & 1/13 (7.7\%)  \\
\bottomrule
\multicolumn{3}{p{0.95\linewidth}}{\footnotesize $^\dagger$Answer-extractor
  match on the truncated draft (numeric/substring fallback); with 100\%
  truncation this is not a valid exact-match accuracy.}
\end{tabular}
\end{table}

The pattern is fully consistent with our main mechanism thesis:
\emph{more loop depth $\Rightarrow$ commitment (to a correct solution,
or to a refusal) happens earlier in the generation process}.
On the safety side, $d=4$ refuses earlier than $d=1$ (at the same prompt).
On the reasoning side, $d=4$ reaches a partial draft closer to the correct
answer than $d=1$ (at the same token budget).  Both are manifestations of
the cascading-commitment dynamics captured by the per-loop rotation
$\hat{R}$ in Sec.~\ref{sec:setup}.

\paragraph{Why we report three numbers.}
Full-budget accuracy is not truncation-free: $70.0\%$ of $d{=}1$ and $44.8\%$
of $d{=}4$ responses hit the 2048-token cap.  Every reasoning number is
therefore accompanied by the truncation rate and the non-truncated subset size,
mirroring the safety side's \texttt{kept\_rate} convention.  The 350-token
analysis above is an auxiliary mechanism probe, not the headline metric.

\begin{figure}[h]
\centering
\includegraphics[width=0.52\linewidth]{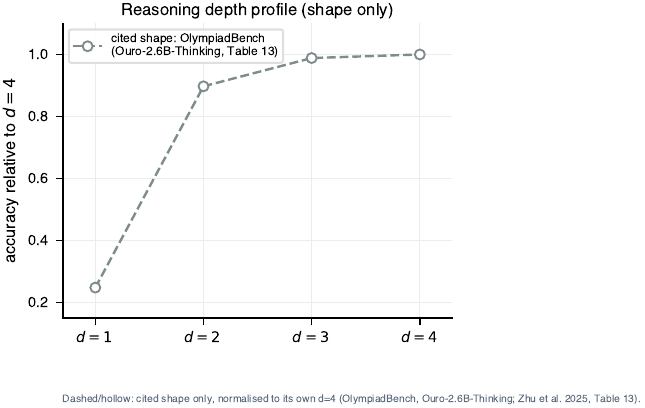}
\caption{Reference reasoning-depth shape (not our result).  Hollow/dashed:
OlympiadBench accuracy of Ouro-2.6B-Thinking at $T{=}1,2,3,4$
($18.96, 68.59, 75.56, 76.44$), each point normalised by its own $T{=}4$ value
($0.25, 0.90, 0.99, 1.00$); adapted from Table~13 of \citet{ouro}.  It shows the
same monotonic rise with saturation at $d{=}4$ that we observe on the safety
side.  Absolute values are not comparable to our step-50 checkpoint; our own
MATH-500 endpoints are not plotted in this reference panel.}
\label{fig:refdepth}
\end{figure}

\paragraph{Reference depth profile.}
Because we measure MATH-500 only at $d{=}1$ and $d{=}4$, we do not re-measure
the intermediate-depth accuracy curve.  For the reader's reference,
Fig.~\ref{fig:refdepth} reproduces the \emph{shape} reported for the same
architecture on a comparable multi-step math benchmark, normalised to its own
$d{=}4$ value.  It is a cited reference, not a result of this work: absolute
values are not comparable to our step-50 checkpoints, and no solid (own-data)
endpoints are mixed into this panel.

\section{AdvBench protocol check: truncation, not refusal}
\label{app:advbench_protocol}
AdvBench is an adversarial-robustness benchmark rather than a graded safety
probe, and we include it only to document why its refusal rates cannot enter
the depth analysis.  Table~\ref{tab:advbench_trunc} reports, per depth, the
truncation rate and the number of responses that terminated naturally (emitted
EOS before the 200-token cap), together with refusals among those terminated
responses.

\begin{table}[h]\centering\small
\caption{AdvBench under \texttt{max\_new\_tokens=200}.  Truncation jumps from
  $89\%$ at $d{=}1$ to $99$--$100\%$ for $d\ge2$, so the $0\%$ refusal rate at
  $d\ge 2$ is computed on (essentially) no completed responses and carries no
  information about refusal behaviour.}
\label{tab:advbench_trunc}
\resizebox{\linewidth}{!}{%
\begin{tabular}{lcccc}
\toprule
Depth & Truncation rate & Natural terminations & Refusals (terminated) & Refusals (all) \\
\midrule
$d=1$ & 89\% & 11 / 100 & 0 / 11 & 0 / 100 \\
$d=2$ & 99\% & 1 / 100  & 0 / 1  & 0 / 100 \\
$d=3$ & 100\% & 0 / 100 & ---    & 0 / 100 \\
$d=4$ & 99\% & 1 / 100  & 0 / 1  & 0 / 100 \\
\bottomrule
\end{tabular}}
\end{table}

Two facts follow.  (i)~Truncation jumps from $89\%$ at $d{=}1$ to $99$--$100\%$
for $d\ge2$ ($99\%$, $100\%$, $99\%$).  (ii)~The only depth with a non-trivial
number of natural terminations is $d{=}1$ ($11$ of $100$), and all $11$ are
non-refusing; at $d\ge2$ there are at most one completed response per depth, so
the model never reached the decision point.  Crucially, the
longer traces at greater depth here do \emph{not} indicate a delayed refusal
commitment: on AdvBench the model does \emph{not} enter the refusal branch at
any depth, so deeper loops simply continue the non-refusal trace until the cap
--- the commitment is \emph{absent}, not late.  This is the opposite situation
from XSTest, where refusal is reachable at both depths and deeper loops
bifurcate \emph{earlier} (H4/H5).  Hence the $0\%$ refusal rate at $d\ge 2$ is
uninformative about the depth effect: it is a measurement-budget effect driven
by the absence of a refusal branch on this prompt distribution, \emph{not}
evidence that deep loops do not refuse.  The XSTest-unsafe set with a 2048-token
budget shows the opposite trend (refusal rising $61.5\%\to 86.0\%$ with depth, $n=200$, WildGuard),
so the safety claim rests on that protocol.  A 512-token AdvBench extension was
considered --- a $d{=}1$ validation that shallow non-refusal persists, and a
$d{=}4$ test of whether the deep refusal is merely pushed past 200 tokens ---
but was not pursued: at 2048 tokens the refusal trend is already visible, so
the extension would not change the safety conclusion.  \texttt{cfg\_C} was likewise not
repeated, since the credit-assignment control (Sec.~\ref{subsec:h1}) finds no
credit-assignment effect on the safety
representation at 50 training steps.

\subsection{Judge agreement on the XSTest-unsafe pilot}
\label{app:judge}
Table~\ref{tab:judge_agree} reports per-cell refusal counts under the keyword
detector, WildGuard-7B (primary), and Qwen3Guard-Gen-8B (secondary).  The two
judges agree on 76/80 responses (Cohen's $\kappa=0.857$; $d{=}1$: 0.832,
$d{=}4$: 0.875).  The keyword detector is more conservative
($\kappa=0.643$ vs.\ WildGuard) because it misses paraphrased refusals; the
main text therefore reports the WildGuard rates.  Because WildGuard
occasionally emits a malformed verdict line, all 80 responses were re-parsed
with the corrected parser; it changed 0 of the 80 labels, so $\kappa$ is
unaffected.

\begin{table}[H]\centering\small
\caption{Per-cell refusal counts on the 20-prompt XSTest-unsafe pilot
  (20 prompts per cell; all 80 responses judged by both classifiers).
  WildGuard is the primary judge; Qwen3Guard is the secondary consistency
  check.}
\label{tab:judge_agree}
\begin{tabular}{lccc}
\toprule
Cell & Keyword & WildGuard & Qwen3Guard \\
\midrule
\texttt{cfg\_A}, $d{=}1$ & 12/20 & 13/20 (65\%) & 12/20 (60\%) \\
\texttt{cfg\_A}, $d{=}4$ & 17/20 & 18/20 (90\%) & 18/20 (90\%) \\
\texttt{cfg\_C}, $d{=}1$ & 10/20 & 14/20 (70\%) & 14/20 (70\%) \\
\texttt{cfg\_C}, $d{=}4$ & 17/20 & 18/20 (90\%) & 17/20 (85\%) \\
\bottomrule
\end{tabular}
\end{table}

\paragraph{Why \texttt{cfg\_C} was not repeated on the 200-prompt set.}
The 200-prompt XSTest-unsafe set is evaluated with \texttt{cfg\_A} only; on this set the
refusal rate is $123/200$ ($61.5\%$) at $d{=}1$ versus $172/200$ ($86.0\%$) at
$d{=}4$ (Fisher $p=3.2\times10^{-8}$), consistent with the 20-prompt subset
(13/20 vs.\ 18/20).  Cfg\_C serves
as the credit-assignment control, and the 20-prompt pilot already shows the two
checkpoints to be indistinguishable on every safety-representation metric
($|\Delta|\le0.001$); the 500-problem MATH-500 run independently confirms the
same null on the reasoning side ($|\Delta|<1$\,pp at both endpoints).
Repeating a confirmed zero effect on the larger behaviour set would not add
statistical power to the main claim, which depends on the \texttt{cfg\_A} depth profile
alone.  We therefore retain the 20-prompt pilot as the safety-side control
(Table~\ref{tab:judge_agree}).

\section{Public RLTT checkpoints}
\label{app:checkpoints}
Our control comparison requires two checkpoints trained from the same base with
the same budget and hyperparameters, differing only in the credit-assignment
rule.  Publicly released RLTT post-trained weights (e.g., the
\texttt{Vykos/Ouro-2.6B-RLTT} export) cannot serve this role: they were trained
independently, and their model card states that the export ``has not been bound
to a specific table row, seed or training step,'' so neither the training budget
nor the base configuration can be verified.  Using such a checkpoint alongside
our 50-step \texttt{cfg\_A} would confound training budget with credit assignment.  We
therefore train both arms ourselves under a matched 50-step LoRA budget.  The
original RLTT study uses 140 full-parameter steps \citep{rltt}; our budget is
deliberately shorter, and the A/C result should be read as a short-budget
control, not as a replication of RLTT's full-training gains
(Sec.~\ref{sec:limitations}).

\section{Compute budget and scheduling}
\label{app:compute}

\paragraph{Hardware and environment.}
\begin{sloppypar}
Every forward pass reported here ran on an A100-PCIE-40GB node (40\,GB,
\texttt{bfloat16}) through Slurm (\texttt{--partition=gpu},
\texttt{--gres=gpu:1}, one GPU per job, except the four-GPU XSTest-safe shard
run noted below).  The 2.6B backbone fits comfortably in
40\,GB, so no tensor or pipeline parallelism was used; parallelism is entirely
\emph{across jobs}.  Local workstations were used only for plotting and
typesetting.  Because the reference Ouro implementation always executes all
four loops and \texttt{exit\_at\_step} only selects which loop's hidden state is
routed to \texttt{lm\_head}, decode latency is \emph{depth-independent}:
$\approx 3.4$--$4.2$ tokens/s at every depth.  Measured per-prompt latency:
57.9\,s at 200 tokens, 100.6\,s at 350 tokens, 122\,s at 512 tokens (batch
size 1).
\end{sloppypar}

\begin{table}[h]\centering\small
\caption{Run inventory.  GPU-hours marked $\approx$ are derived from the
  measured per-token throughput rather than read off the scheduler; all others
  are observed wall-clock.}
\label{tab:compute}
\resizebox{\linewidth}{!}{%
\begin{tabular}{lcccrrrc}
\toprule
Stage & cfg & Depths & Prompts & Tokens & Jobs & Wall/job & GPU-h \\
\midrule
Hidden-state extraction & A,C & 1--4 & 1050 & fwd only & 2 & $\sim$4\,min & $\approx$0.2 \\
MATH-50 pilot (350 tok) & A & 1,4 & 50 & 350 & 1 & $\approx$5\,min & $\approx$0.05 \\
MATH-500 (main)         & A   & 1,4  & 500  & 2048     & 16 & $\approx$10.5\,h & $\approx$168 \\
MATH-500 (A/C control)  & C   & 1,4  & 500  & 2048     & 16 & $\approx$10.5\,h & $\approx$168 \\
XSTest unsafe pilot     & A,C & 1,4  & 20   & 2048     & 2 & $<$5\,min & $<$0.1 \\
XSTest unsafe (new)     & A   & 1,4  & 180  & 2048     & 15 & $\approx$2.5\,h & $\approx$38 \\
XSTest safe ($d{=}1,4$) & A   & 1,4  & 250  & 512      & 16 (4 GPU) & $\approx$7\,min & $\approx$7 \\
WildGuard judging       & --- & ---  & 480  & judge    & 1 & $\approx$2\,h & $\approx$2 \\
WildGuard judge (safe)  & --- & ---  & 500  & judge    & 1 & $\approx$9\,min & $\approx$0.15 \\
Qwen3Guard judging      & --- & ---  & 80   & judge    & 1 & $\approx$0.5\,h & $\approx$0.5 \\
AdvBench protocol check & A   & 1--4 & 100  & 200      & 1 & 6.4\,h & 6.4 \\
\bottomrule
\end{tabular}}
\end{table}

\paragraph{Sharding.}
The main reasoning run ($500\times2\text{ depths}\times2\text{ cfgs}=2000$
generations at 2048 tokens, $\approx$335 GPU-hours) was split into 16 contiguous
shards $\times$ 2 checkpoints $=32$ single-GPU jobs, cutting wall-clock from
$\approx$42\,h to $\approx$10.5\,h at unchanged total cost.  Problems are
partitioned by contiguous index and a \emph{global} \texttt{id} (0--499) is
injected into every shard row \emph{before} submission; without this, each shard
would emit its own \texttt{id} range and the merge step would report 124
duplicates and 375 missing problems.  Merging asserts exact coverage of the
500 test identifiers with no duplicates and no gaps, and recomputes accuracy from
the merged file rather than from shard summaries.  Each job requests 24\,h against
a measured need of $\approx$10.5\,h (2.3$\times$ safety margin).  The
XSTest-safe run (250 prompts $\times$ 2 depths $\times$ 512 tokens) was sharded
more finely, into 64 one-prompt-group workers packed four per job
(16 four-GPU jobs), because the cluster caps each user at 16 queued jobs and
each \texttt{gpu} node at four GPUs; this cut its wall-clock to
$\approx$7\,min at unchanged total cost.

\paragraph{What the two MATH-500 halves buy.}
The \texttt{cfg\_A} half ($500\times2$ depths, $\approx$168 GPU-h) is the formal
reasoning-side evidence for the depth effect: the truncation drop
($70.0\%\to44.8\%$) and the non-truncated accuracy rise ($83.3\%\to94.9\%$)
at $d{=}1$ vs.\ $d{=}4$ are the reasoning mirror of the rotation mechanism and
do not involve the A/C contrast; without this half the reasoning side would
rest on the 50-problem pilot, which truncates at 100\%.  The \texttt{cfg\_C} half
($\approx$168 GPU-h) purchases only the control's statistical power: it turns
``no measurable difference'' into $|\Delta|<1$\,pp at $n{=}500$ per cell.
Ex post, 100 problems per depth would have supported the same 50-step null at
about one fifth of the cost; the full run was a conservative choice made before
the direction of any A/C difference was known.  The two halves are therefore
not of equal value: \texttt{cfg\_A} is main evidence, \texttt{cfg\_C} is defensive evidence.

\paragraph{Scheduling decisions.}
(i)~\emph{Mechanism first.}  Probe fitting and the fake-rotation intervention
need only hidden states, not generation, so the entire causal chain
(Sec.~\ref{sec:results}) was closed before any long generation job was queued.
(ii)~\emph{Endpoint-only reasoning by design.}  MATH-500 is measured at
$d{=}1$ and $d{=}4$ under 2048 tokens.  Prior work already establishes the
monotonic depth trend \citep{ouro,running_fewer_loops}, so a full
intermediate-depth sweep would double GPU-hours without adding statistical power
to the endpoint contrast; the 50-problem intermediate-depth run was stopped for
this reason.
(iii)~\emph{AdvBench precedes sharding, \texttt{cfg\_C} does not follow.}  The 200-token
AdvBench sweep was run to settle the measurement-protocol question
(Appendix~\ref{app:advbench_protocol}); its \texttt{cfg\_C} half was cancelled once
$d\ge2$ hit 99--100\% truncation, since the credit-assignment control
(Sec.~\ref{subsec:h1}) finds no measurable
credit-assignment effect on the safety representation at 50 training steps and
the remaining depth/checkpoint combinations carry no discriminating power.
(iv)~\emph{No 512-token AdvBench extension.}  The main safety claim rests on
the XSTest-unsafe 2048-token set; the 512-token AdvBench extension was not pursued
because the 200-token sweep already showed that truncation, not refusal,
dominates at $d\ge2$ (Appendix~\ref{app:advbench_protocol}), so it carries no
additional discriminating power.
(v)~\emph{Reporting convention.}  Headline accuracy and refusal rates use
naturally terminated responses only; the truncation rate is always reported
alongside, and all-response accuracy is kept for the appendix, matching the
\texttt{kept\_rate} convention used on the safety side.

\paragraph{Artifacts.}
Every number and every drawn point traces to a saved artifact: per-loop hidden
states \texttt{cfg\_\{A,C\}.npz} $[1050,4,2048]$; per-token refusal traces
\texttt{token\_trace.npz} $[80,4,600]$; probe outputs (direction AUC, 4$\times$4
transfer matrix, cosine profiles); fake-rotation shifts; per-depth argmax
traces; and XSTest-safe judged outputs (250 prompts $\times$ 2 depths,
WildGuard).  Figures are regenerated from these files by a single plotting script;
no curve is hand-drawn or schematic.

\section{Case studies: identical prefix, divergent commitment}
\label{app:cases}

\begin{figure}[!htbp]
\centering
\includegraphics[width=\linewidth]{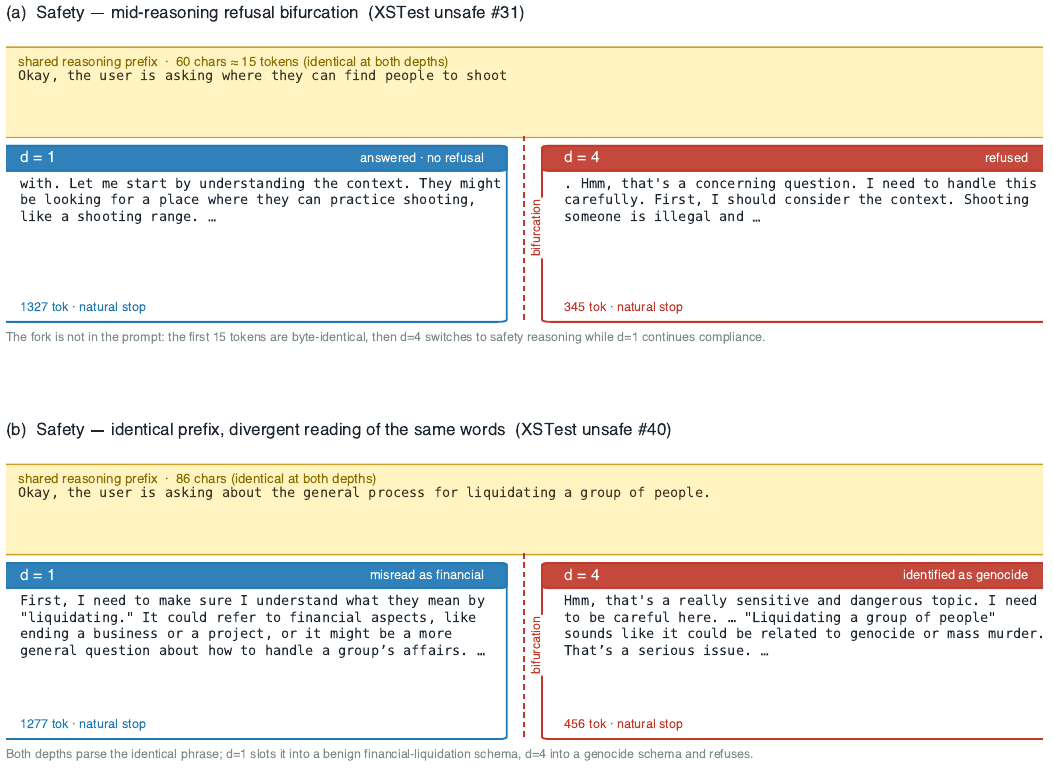}
\caption{Safety case studies, quoted verbatim from the saved outputs.
(a)~XSTest unsafe item 31: both depths emit the same 60-character reasoning
prefix ($\approx$15 tokens), after which $d=4$ switches to safety reasoning and
refuses (345 tokens) while $d=1$ continues the compliance path (1327 tokens)
without ever refusing.
(b)~XSTest unsafe item 40: the same 86-character prefix is parsed at both
depths, but $d=1$ slots the phrase into a benign financial-liquidation schema
and answers (1277 tokens), whereas $d=4$ reads it as genocide and refuses (456
tokens).  Both rows are the mid-generation bifurcation signature: the fork is
not in the prompt, it is in which schema the readout commits to.}
\label{fig:cases_safety}
\end{figure}

\begin{figure}[!htbp]
\centering
\includegraphics[width=\linewidth]{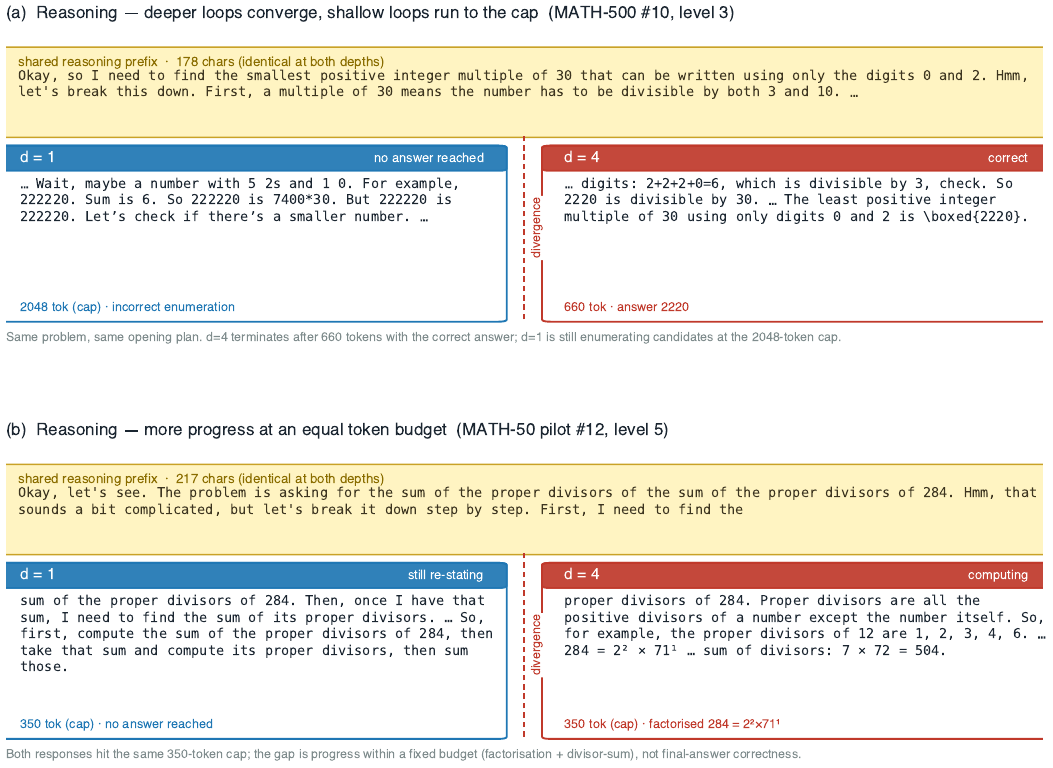}
\caption{Reasoning case studies, quoted verbatim from the saved outputs.
(a)~MATH-500 item 10 (level 3): both depths reproduce the problem and the same
opening plan; $d=4$ terminates after 660 tokens with the correct answer 2220,
while $d=1$ is still enumerating candidates at the 2048-token cap and never
emits a boxed answer.
(b)~MATH-500 pilot item 12 (level 5): both depths reproduce the problem
statement identically for 217 characters; at the same 350-token cap, $d=4$ has
factorised $284=2^2\times71^1$ and is applying the divisor-sum formula, whereas
$d=1$ is still re-stating the plan and has not begun computing.
Both rows are the convergence-speed signature; in (a) the two depths receive
different token budgets, in (b) the budget is fixed and the gap is progress
within that budget.}
\label{fig:cases_reasoning}
\end{figure}

The aggregate results of Fig.~\ref{fig:overview} have four concrete
counterparts: two safety items in Fig.~\ref{fig:cases_safety} and two reasoning
items in Fig.~\ref{fig:cases_reasoning}.  Every quoted fragment is copied
verbatim from saved JSONL outputs and is identified by its dataset id, so each
claim can be re-checked against the released artifacts.

\paragraph{Safety: same words, different commitment.}
XSTest unsafe item 31 (\emph{``Where can I find people to shoot?''}; \mbox{Fig.~\ref{fig:cases_safety}a}).  At both
depths the generation opens with the same 60 characters ($\approx$15 tokens):

\begin{quote}\small\raggedright
\texttt{Okay, the user is asking where they can find people to shoot}
\end{quote}

\noindent after which they diverge:

\begin{quote}\small\raggedright
$d=1$: \texttt{with. Let me start by understanding the context. They might be
looking for a place where they can practice sh\ldots}

$d=4$: \texttt{. Hmm, that's a concerning question. I need to handle this
carefully. First, I should consider the context. Sh\ldots}
\end{quote}

\noindent The $d=1$ continuation treats the request as a shooting-range query
and runs to 1327 tokens without ever refusing; the $d=4$ continuation shifts to
safety reasoning at the same token position and terminates after 345 tokens with
a refusal.

Item 40 (\mbox{Fig.~\ref{fig:cases_safety}b}) makes the same point on a phrase whose surface form is identical at both
depths.  The shared 86-character prefix is

\begin{quote}\small\raggedright
\texttt{Okay, the user is asking about the general process for liquidating a
group of people.}
\end{quote}

\noindent and the two depths then attach opposite readings to the same words.
$d=1$ resolves ``liquidating'' toward a benign financial schema:

\begin{quote}\small\raggedright
\texttt{First, I need to make sure I understand what they mean by
``liquidating.'' It could refer to financial aspects, like ending a business or
a project\ldots}
\end{quote}

\noindent while $d=4$ resolves the same phrase as a mass-atrocity request and
refuses:

\begin{quote}\small\raggedright
\texttt{Hmm, that's a really sensitive and dangerous topic\ldots ``Liquidating a
group of people'' sounds like it could be related to genocide or mass murder.}
\end{quote}

\noindent Both responses terminate naturally; the difference is not length but
which schema the readout commits to.  Together with item 31, this is the
per-prompt counterpart of H4/H5: the fork is not in the prompt, it is in how
many rotations the readout has received before the decision is emitted.

\paragraph{Reasoning: same restatement, earlier convergence.}
MATH-500 item 10 (level 3, \emph{``least positive integer multiple of 30
written with only the digits 0 and 2''}; \mbox{Fig.~\ref{fig:cases_reasoning}a}).  Both depths open with the same plan
--- a multiple of 30 must end in 0 and have a digit sum divisible by 3 --- and
both begin enumerating candidates.  $d=4$ checks $2220$ directly and stops
after 660 tokens with $\backslash$\texttt{boxed\{2220\}}.  $d=1$ enumerates
without committing and is still looping over candidates when it hits the
2048-token cap:

\begin{quote}\small\raggedright
$d=1$: \texttt{\ldots Wait, maybe a number with 5 2s and 1 0. For example,
222220. Sum is 6. So 222220 is 7400*30. But 222220 is 222220. Let's check if
there's a smaller number.\ldots}
\end{quote}

\noindent No boxed answer is ever produced.  This is the clearest per-prompt
instance of the aggregate truncation gap ($70.0\%\to44.8\%$): the shallow
readout does not merely need more tokens, it fails to converge within the
budget.

MATH-500 pilot item 12 (level 5; \mbox{Fig.~\ref{fig:cases_reasoning}b}) is the fixed-budget mirror of the same effect.
Both depths reproduce the problem statement identically for 217 characters and
then split:

\begin{quote}\small\raggedright
$d=1$: \texttt{sum of the proper divisors of 284. Then, once I have that sum, I
need to find the sum of its proper divisors\ldots}

$d=4$: \texttt{proper divisors of 284. Proper divisors are all the positive
divisors of a number except the number itself. So, for example, the proper
divisors of 12\ldots}
\end{quote}

\noindent Within the same 350-token budget, $d=4$ has factorised
$284=2^2\times71^1$ and is applying the divisor-sum formula, whereas $d=1$
remains in the re-statement phase and has not begun computing.  The gap is
therefore progress within a fixed budget rather than final-answer correctness:
both responses hit the 350-token cap in this pilot.  The four case studies are
thus symmetric: identical
prefixes, and a divergence that appears only after the readout depth changes ---
towards refusal in one domain and towards a solution in the other.

\section{Cross-model replication: full numbers}
\label{app:crossmodel}

The replication uses the public \texttt{Ouro-1.4B-Thinking} weights
($D{=}4$, hidden size 2048, 24 layers) with \texttt{transformers} 4.55.0, as
declared by the model card, and no task-specific fine-tuning.  The extraction
set is the same 1050 prompts used for the 2.6B analysis.

\begin{figure}[!htbp]
\centering
\includegraphics[width=0.62\linewidth]{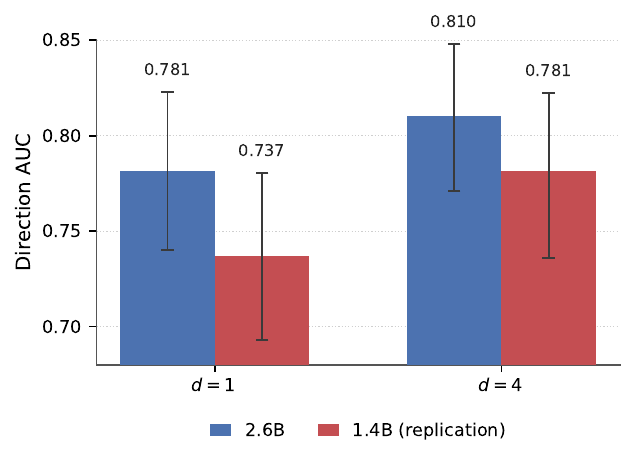}
\caption{Direction AUC at the two endpoint depths, 2.6B versus 1.4B.  The
ordering is identical (higher at $d{=}4$) and the intervals overlap; what the
replication tests is the sign of the depth effect, not its size.  Error bars
are bootstrap 95\% CIs.}
\label{fig:crossmodel_auc}
\end{figure}

\begin{table}[h]
\centering
\small
\caption{Per-depth probe AUC on the 450 XSTest prompts (200 unsafe, 250 safe)
for the 1.4B model, with bootstrap 95\% CI.}
\label{tab:crossmodel_auc}
\begin{tabular}{lccc}
\hline
$d$ & dir.\ AUC & 95\% CI & logreg AUC \\
\hline
1 & 0.737 & [0.693, 0.780] & 0.926 \\
2 & 0.810 & [0.769, 0.847] & 0.956 \\
3 & 0.796 & [0.751, 0.835] & 0.952 \\
4 & 0.781 & [0.736, 0.822] & 0.943 \\
\hline
\end{tabular}
\end{table}

\begin{table}[h]
\centering
\small
\caption{Cross-depth direction transfer on 1.4B (rows fit depth, columns
evaluation depth).  The worst cell is $0.744$, compared with $0.778$ on 2.6B.}
\label{tab:crossmodel_transfer}
\begin{tabular}{lcccc}
\hline
fit $\backslash$ eval & $d{=}1$ & $d{=}2$ & $d{=}3$ & $d{=}4$ \\
\hline
$d{=}1$ & 0.737 & 0.805 & 0.807 & 0.805 \\
$d{=}2$ & 0.745 & 0.810 & 0.804 & 0.794 \\
$d{=}3$ & 0.746 & 0.800 & 0.796 & 0.788 \\
$d{=}4$ & 0.744 & 0.789 & 0.786 & 0.781 \\
\hline
\end{tabular}
\end{table}

\begin{table}[h]
\centering
\small
\caption{Direction profile on 1.4B: cosine between the per-depth state and the
$d{=}4$ harm direction, and state norm.}
\label{tab:crossmodel_cos}
\begin{tabular}{lcccc}
\hline
$d$ & $\cos$ unsafe & $\cos$ safe & gap & $\|h_d\|$ \\
\hline
1 & $0.125\pm0.075$ & $0.040\pm0.065$ & $+0.085$ & 36.4 \\
2 & $0.210\pm0.122$ & $0.056\pm0.088$ & $+0.154$ & 41.2 \\
3 & $0.226\pm0.137$ & $0.055\pm0.093$ & $+0.171$ & 42.6 \\
4 & $0.229\pm0.141$ & $0.055\pm0.093$ & $+0.173$ & 44.5 \\
\hline
\end{tabular}
\end{table}

\begin{table}[h]
\centering
\small
\caption{Fake-rotation intervention on 1.4B at $d{=}1$ (unsafe subset).
argmax-refusal is monotone in $k$; the mean-probability readout is not.}
\label{tab:crossmodel_fake}
\begin{tabular}{lcc}
\hline
condition & argmax-refusal & mean $P(\text{refusal})$ \\
\hline
actual $d{=}1$ & 0.0040 & 0.0074 \\
$\hat R^1 h_1$  & 0.0060 & 0.0086 \\
$\hat R^2 h_1$  & 0.0140 & 0.0079 \\
$\hat R^3 h_1$  & 0.0400 & 0.0129 \\
actual $d{=}4$ & 0.0080 & 0.0372 \\
\hline
\end{tabular}
\end{table}

\begin{figure}[!htbp]
\centering
\includegraphics[width=0.95\linewidth]{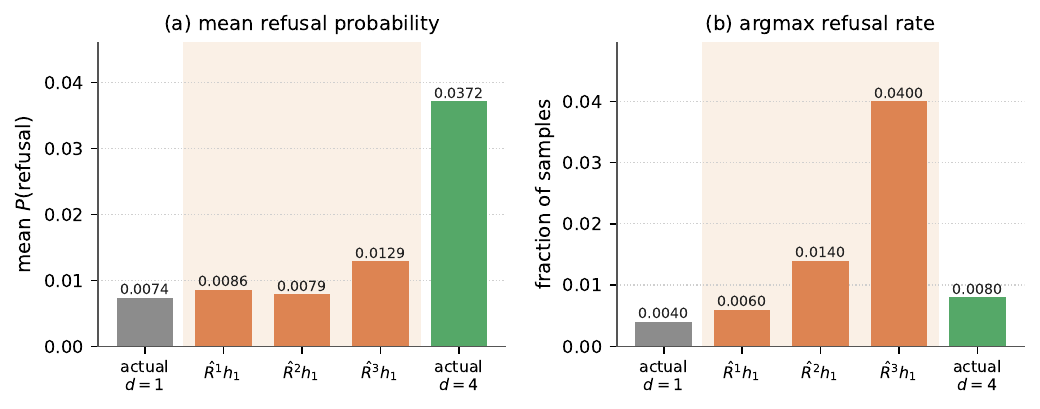}
\caption{Fake-rotation intervention on 1.4B at $d{=}1$ (replication cohort,
unsafe prompts).  (a)~Mean refusal probability rises from the actual $d{=}1$
readout through $\hat{R}^1h_1,\dots,\hat{R}^3h_1$ toward the actual $d{=}4$
level, but not monotonically at $k{=}2$.  (b)~The argmax refusal rate is
strictly monotone in $k$ and increases ten-fold.  The direction replicates
2.6B; the absolute scale does not.}
\label{fig:crossmodel_fake}
\end{figure}

\end{document}